\documentclass[a4paper,twoside]{article}

\usepackage{epsfig}
\usepackage{subcaption}
\usepackage{calc}
\usepackage{amssymb}
\usepackage{amstext}
\usepackage{amsmath}
\usepackage{amsthm}
\usepackage{multicol}
\usepackage{pslatex}
\usepackage{apalike}
\usepackage{algorithm2e}
\usepackage[bottom]{footmisc}
\usepackage{booktabs}
\usepackage{tikz}
\usepackage{multirow}
\usepackage{tabularx}
\usetikzlibrary{shapes.geometric, positioning, calc, arrows.meta, backgrounds, fit}
\usepackage{SCITEPRESS}     

\begin{document}
\title{UAVLM: Efficient Real-Time VLMs for UAVs through Content-Aware Token Pruning}

\author{\authorname{Anonymous Authors}\affiliation{Anonymous Institution}}

\author{\authorname{Minne A. Schalekamp\sup{1,2}, Alexander van der Werff\sup{2} and Maruf A. Dhali\sup{1}\orcidAuthor{0000-0002-7548-3858}}
\affiliation{\sup{1}Artificial Intelligence, Bernoulli Institute, University of Groningen, 9747 AG, Groningen, The Netherlands}
\affiliation{\sup{2}AirHub B.V., Zuiderpark 7, 9724 AD, Groningen, The Netherlands}
\email{\{minne, alexander\}@airhub.nl, m.a.dhali@rug.nl}
}


\abstract{
Unmanned Aerial Vehicles (UAVs) increasingly depend on advanced autonomy, which requires robust perception and reasoning about their environment. Vision-Language Models (VLMs) provide strong open-vocabulary visual reasoning, but their computational demands limit deployment on resource-constrained UAV systems. The proposed Ultra-light Adaptive Vision-Language Model (UAVLM) introduces a training-free, two-stage token-pruning architecture between the vision encoder and the projection layer, in which the second stage reallocates part of the token budget based on randomness or redundancy. UAVLM is evaluated quantitatively on six multimodal benchmarks (TextVQA, GQA, ScienceQA, MME, POPE, and MME-RealWorld) using three Large Language and Vision Assistant (LLaVA) variants (LLaVA-1.5, LLaVA-NeXT, and LLaVA-FastViTHD), and qualitatively on representative UAV video imagery through a custom retrospective demo program. Results indicate that up to 90\% of visual tokens can be discarded while maintaining over 92\% of baseline accuracy for LLaVA-1.5 and LLaVA-NeXT, with inference latency reduced by up to 67.2\%. The benefits of pruning increase with the baseline token count. Qualitative evaluation demonstrates that meaningful scene descriptions are preserved under aggressive pruning, and that accuracy is determined primarily by the model and video content rather than the pruning configuration. These findings indicate that content-aware token pruning is viable for deploying VLMs in resource-constrained UAV environments.
}

\onecolumn \maketitle \normalsize \setcounter{footnote}{0} \vfill

\section{\uppercase{Introduction}}
\label{sec:introduction}
In recent years, Unmanned Aerial Vehicles (UAVs) have developed into widely used autonomous systems. Their effectiveness in agriculture, infrastructure inspection, logistics, and disaster response depends on advanced on-board perception and the capacity to interpret unstructured environments \cite{ahmed2022uavadvances,mohamed2020uavsmartcities,krichen2023uavdisaster}. However, UAVs are constrained by limited energy and computing resources, and executing complex missions still requires skilled operators. Consequently, any intelligence integrated into these systems must not only be efficient but also capable of generalizing beyond established task categories \cite{elmeseiry2021uav}.

Conventional computer-vision pipelines fall short of this requirement: they rely on supervised training on large labeled datasets and are restricted to closed sets of categories, limiting generalization to novel settings \cite{voulodimos2018computervision,deng2009imagenet}. Vision-Language Models (VLMs), the image-text members of the broader class of Large Multimodal Models such as GPT-4 and Gemini \cite{openai2024gpt4,geminiteam2025gemini,huang2024lmm}, directly address these limitations. By coupling a vision encoder with a Large Language Model (LLM), VLMs perform open-vocabulary, zero-shot visual reasoning, building on image-text encoders such as Contrastive Language-Image Pre-training (CLIP) \cite{radford2021clip}, and offer a natural-language interface. Their task-agnostic design generalizes to novel environments without task-specific retraining, making them well-suited to the diverse, safety-critical settings in which UAVs operate \cite{liu2023llava}. However, this versatility comes at a computational cost: the multimodal architecture is heavy and slow at inference, which currently bars real-time deployment on edge platforms such as UAVs, and conventional task-specific models therefore remain preferable where low latency is paramount \cite{zhang2024vlm,sharshar2025vlmedge}.

In VLMs, the dominant cost is the language model's processing of the visual tokens emitted by the vision encoder, which scales with the number of those tokens. Reducing the visual-token count, therefore, directly lowers end-to-end latency, and token pruning has emerged as a leading strategy for accelerating VLM inference \cite{chen2024fastv,zhang2025sparsevlm,zhang2025fastervlm}. Pruning, however, trades representational richness for speed: discarding visual tokens lowers latency but risks degrading accuracy, and navigating this trade-off without significantly compromising visual understanding is the central challenge. Many existing methods either require additional training to learn pruning decisions \cite{wang2022efficientvlm} or operate within the language-model layers, making pruning dependent on a partial inference pass \cite{chen2024fastv,zhang2025sparsevlm}.

The Ultra-light Adaptive Vision-Language Model (UAVLM) proposed here addresses these limitations with a training-free, two-stage, content-aware token-pruning module inserted between the vision encoder and the projection layer. Its second stage reallocates part of the token budget based on randomness or redundancy, counteracting the dense clustering of attention-selected tokens. By pruning before projection, UAVLM removes redundant visual tokens without additional training, learned parameters, or language-model inference, and integrates as a plug-and-play component into existing pre-trained VLMs.

In this article, the UAVLM is evaluated quantitatively across six multimodal benchmarks \cite{singh2019textvqa,hudson2019gqa,lu2022scienceqa,fu2024mme,li2023pope,zhang2025mmerealworld} and three Large Language and Vision Assistant (LLaVA) variants (LLaVA-1.5 \cite{liu2024improvedllava}, LLaVA-NeXT \cite{liu2024llavanext}, and LLaVA-FastViTHD \cite{vasu2025fastvlm}), where up to 90\% of visual tokens can be discarded while retaining over 92\% of baseline accuracy, with inference-latency reductions of up to 67.2\%. Using a live-capable pipeline, we further conduct a qualitative study on real UAV imagery, where meaningful scene descriptions are preserved under aggressive pruning. Finally, the benefit of pruning scales with a model's baseline visual-token count, with models that emit more tokens benefiting most from aggressive pruning.

\section{\uppercase{Related Works}}
\label{sec:related-works}
This section briefly discusses the foundations on which UAVLM builds, from Large Language Models and Vision-Language Models to visual-token efficiency and the LLaVA framework.

\paragraph{Large Language Models} Modern LLMs are built on the Transformer \cite{vaswani2017attention}, whose self-attention replaced the recurrent and convolutional designs that preceded it. Transformer language models fall into encoder-decoder \cite{lewis2019bart,raffel2020t5,tay2023ul2}, encoder-only \cite{devlin2019bert,liu2019roberta,lan2020albert,he2021deberta}, and decoder-only \cite{radford2018gpt,radford2019zeroshot} families. Among these, the decoder-only design now dominates open-ended generation and underpins the open backbones adopted in this work, including LLaMA, Qwen, Mistral, and Vicuna \cite{touvron2023llama,bai2023qwen,jiang2023mistral,chiang2023vicuna,yang2024qwen2,zhao2025llm}. Such models are increasingly evaluated as general-purpose reasoners \cite{chang2024llmeval}.

\begin{figure*}[!htbp]
    \centering
    \begin{subfigure}[b]{\linewidth}
        \centering
        \resizebox{0.68\linewidth}{!}{\begin{tikzpicture}[
	    node distance=1.5cm and 1cm,
	    module/.style={
	        rectangle,
	        rounded corners=5pt,
	        minimum height=0.8cm,
	        inner sep=8pt,
	        align=center,
	        font=\large
	    },
	    textlabel/.style={
	        font=\bf\large,
	        anchor=west
	    }
	]
		\definecolor{bgorange}{RGB}{255, 232, 222}
		\definecolor{bgblue}{RGB}{225, 235, 255}
		\definecolor{bggreen}{RGB}{235, 255, 235}

		\node[module, fill=bgblue, minimum width=4cm] (input) at (0, 0) {
		    \includegraphics[width=3.6cm]{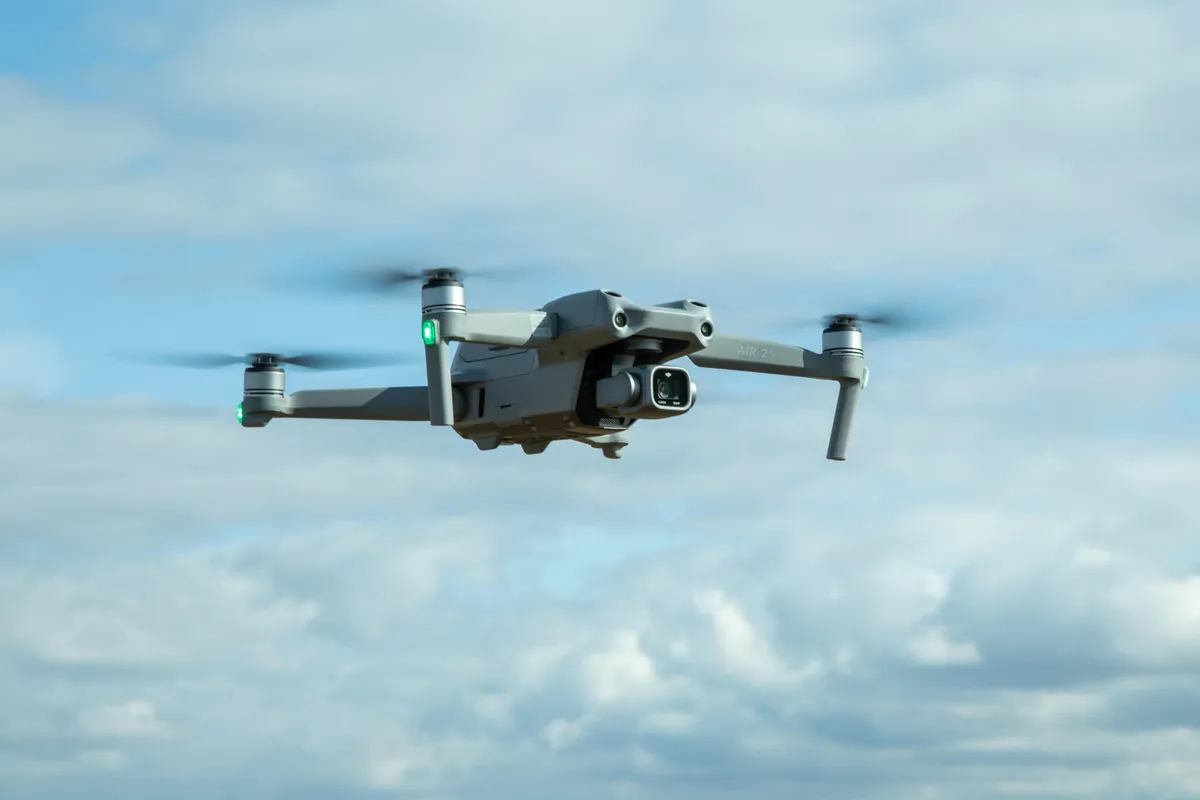} \\[0.16cm]
		    Describe the object \\ in the image
		};
		\node[module, fill=bgorange, minimum width=2cm, minimum height=1.92cm, right=of input] (vlm) {\textbf{VLM}};
		\node[module, fill=bggreen, minimum width=4cm, right=of vlm] (output) {
		    A gray quadcopter drone with a mounted camera \\
		    hovers in the air against a backdrop of \\
		    blue sky and white clouds.
		};

		\node[textlabel, above=0cm of input] {Input};
		\node[textlabel, above=0cm of output] {Output};

		\draw[->, >=LaTeX, thick, color=black] ($(input.east) + (0.1,0)$) -- ($(vlm.west) + (-0.1,0)$);
		\draw[->, >=LaTeX, thick, color=black] ($(vlm.east) + (0.1,0)$) -- ($(output.west) + (-0.1,0)$);
	\end{tikzpicture}}
        \caption{High-level pipeline mapping visual and textual input through the VLM to a natural-language response.}
        \label{fig:related-vlm-pipeline-highlevel}
    \end{subfigure}
    \par\bigskip
    \begin{subfigure}[b]{\linewidth}
        \centering
        \resizebox{0.68\linewidth}{!}{\begin{tikzpicture}[
	    node distance=1.5cm and 1cm,
	    module/.style={
	        rectangle,
	        rounded corners=5pt,
	        minimum height=0.8cm,
	        inner sep=8pt,
	        align=center,
	        font=\bf\large
	    },
	    textlabel/.style={
	        font=\large,
	        anchor=west
	    }
	]
	    \definecolor{bgorange}{RGB}{255, 232, 222}
	    \definecolor{bgblue}{RGB}{225, 235, 255}
	    \definecolor{bggrey}{RGB}{240, 240, 245}
	    \definecolor{bggreen}{RGB}{235, 255, 235}

	    \node[module, fill=bgblue, minimum width=4cm] (vision) at (0,0) {Vision Encoder};
	    \node[module, fill=bgorange, minimum width=4cm, right=of vision] (projection) {Projection};
	    \node[module, fill=bggreen, minimum width=4cm, right=of projection] (llm) {LLM};

	    \node[textlabel, left=of vision] (image) {Image};
	    \node[textlabel, below=0.6cm of image] (text) {Text};
	    \node[textlabel, right=of llm] (output) {Response};

	    \draw[->, >=LaTeX, thick, color=black] ($(image.east) + (0.1,0)$) -- ($(vision.west) + (-0.1,0)$);
	    \draw[->, >=LaTeX, thick, color=black] ($(vision.east) + (0.1,0)$) -- ($(projection.west) + (-0.1,0)$);
	    \draw[->, >=LaTeX, thick, color=black] ($(projection.east) + (0.1,0)$) -- ($(llm.west) + (-0.1,0)$);
	    \draw[->, >=LaTeX, thick, color=black] ($(llm.east) + (0.1,0)$) -- ($(output.west) + (-0.1,0)$);
	    \draw[->, >=LaTeX, thick, color=black] ($(text.east) + (0.1,0)$) -- ++(0, 0) -| ($(llm.south) + (0,-0.1)$);
	\end{tikzpicture}}
        \caption{Component breakdown into a vision encoder, a projection layer, and a language model.}
        \label{fig:related-vlm-pipeline-components}
    \end{subfigure}
    \caption{The VLM pipeline, showing (a) the end-to-end input-to-output flow and (b) its three core components.}
    \label{fig:related-vlm-pipeline}
\end{figure*}

\paragraph{Vision-Language Models} Large Multimodal Models extend LLMs to jointly process images, text, and other modalities \cite{openai2024gpt4,geminiteam2025gemini,huang2024lmm}. Vision-Language Models (VLMs) are the image-text subclass. By mapping visual features into the language model's input space, they overcome the closed-set limitation of supervised recognition, such as ImageNet classification \cite{deng2009imagenet}, and enable open-vocabulary reasoning over visual question answering and instruction-following tasks \cite{antol2015vqa,zhang2024vlm}. Architecturally, a VLM couples a vision encoder, a projection layer, and a language model \cite{liu2023llava}, as shown in Figure \ref{fig:related-vlm-pipeline}. The encoder is typically a contrastively pre-trained image-text model such as CLIP \cite{radford2021clip}, built on the Vision Transformer (ViT) \cite{dosovitskiy2021vit}. Efficiency-oriented variants such as MobileCLIP, built on the FastViT backbone, improve the accuracy-latency trade-off \cite{vasu2024mobileclip,vasu2023fastvit}. In turn, these encoders condition a broad family of instruction-following VLMs \cite{li2023blip2,dai2023instructblip,zhu2023minigpt4}.

\paragraph{Visual Token Efficiency} The dominant VLM cost is the language model's processing of the long, largely redundant visual-token sequence emitted by the encoder, so reducing this sequence is a direct path to faster inference \cite{chen2024fastv}. Beyond token reduction, efficiency can also be pursued through quantization, parameter-efficient tuning, token merging, and early-exit strategies. Token reduction itself has emerged in two families. Encoder-side methods prune before projection: EfficientVLM combines distillation with modal-adaptive pruning \cite{wang2022efficientvlm}, FastVLM replaces the ViT with a hybrid encoder that natively emits fewer tokens \cite{vasu2025fastvlm}, and VisPruner, first introduced as FasterVLM, selects important tokens by the vision encoder's \texttt{[CLS]} attention without training and removes near-duplicates among the remainder by similarity \cite{zhang2025fastervlm}. In-LLM methods prune within the language-model layers using attention observed during partial inference, as in FastV \cite{chen2024fastv} and SparseVLM \cite{zhang2025sparsevlm}. UAVLM follows this training-free, encoder-side approach and evaluates both a randomness-based and a VisPruner-style redundancy-based secondary strategy across models with very different visual-token budgets and in a UAV deployment setting.

\paragraph{LLaVA} LLaVA introduced visual instruction tuning, achieving strong visual reasoning from a simple, data-efficient architecture, and has become one of the most widely adopted open VLM codebases \cite{liu2023llava,cocchi2025llavamore}. Its three principal variants serve as the baselines in this study: LLaVA-1.5 (Vicuna) \cite{liu2024improvedllava,chiang2023vicuna}, LLaVA-NeXT (Mistral) \cite{liu2024llavanext,jiang2023mistral}, and LLaVA-FastViTHD (Qwen2) \cite{vasu2025fastvlm,yang2024qwen2}. They differ chiefly in their vision encoder and, critically, in the number of visual tokens they emit.

\section{\uppercase{Methods}}
\label{sec:methods-architecture}
UAVLM is designed to discard visual tokens based on semantic relevance via a pruning module between the vision encoder and the projection layer in the standard LLaVA pipeline, without modifying model weights. Selecting tokens before the projection layer, from the encoder's own representations, requires no language-model inference, and discarded tokens do not enter the language model, where the dominant computational cost arises.

\begin{figure}[!htbp]
    \centering
    \begin{tikzpicture}[
	    node distance=1.5cm and 1cm,
	    module/.style={
	        rectangle,
	        minimum width=3.2cm,
	        minimum height=3.2cm,
	        inner sep=0pt,
	    }
	]
	    \definecolor{bggrey}{RGB}{230, 230, 235}

	    \node[module, fill=bggrey] (original) at (0, 0) {
	        \includegraphics[width=3.2cm]{images/uav-flying}
	    };
	    \node[module, fill=bggrey, right=of original] (attention) {
	        \includegraphics[width=3.2cm]{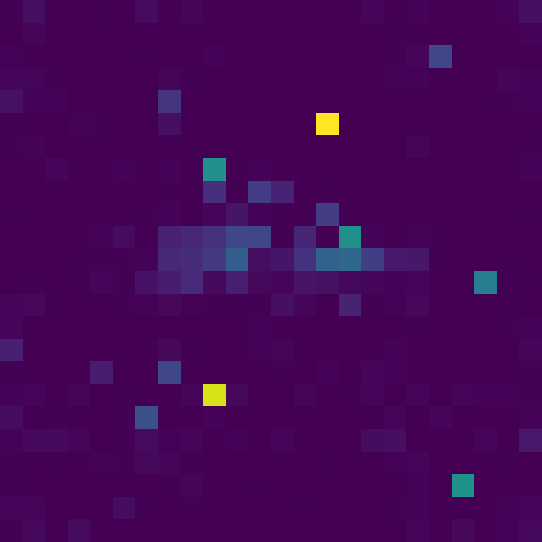}
	    };

	    \draw[->, >=LaTeX, thick, color=black] ($(original.east) + (0.1,0)$) -- ($(attention.west) + (-0.1,0)$);
	\end{tikzpicture}
   	\caption{\texttt{[CLS]} attention map based on an input image.}
   	\label{fig:method-attention-map}
\end{figure}

The pruning criterion exploits a property of the vision encoder's attention. Standard Vision Transformers prepend a learnable \texttt{[CLS]} token that aggregates global semantic information from all spatial patches \cite{dosovitskiy2021vit}. Visualizing the \texttt{[CLS]} attention weights produces a map that localizes the salient subject of the image, as illustrated in Figure \ref{fig:method-attention-map}. Tokens that receive low \texttt{[CLS]} attention contribute minimally to the global representation and can therefore be discarded with minimal effect on downstream reasoning.

\paragraph{Mathematical Framework} A VLM maps an input image $\mathbf{X}_v$ and a textual instruction $\mathbf{X}_q$ to a generated response $\mathbf{X}_a$. The vision encoder $g$ divides the image into $N$ patches and produces the visual feature matrix $\mathbf{Z}_v = g(\mathbf{X}_v) \in \mathbb{R}^{N \times D}$, where $D$ is the hidden dimension. Within an encoder layer, an input $\mathbf{X}$ is projected into query, key, and value matrices through learned weights $\mathbf{W}_Q, \mathbf{W}_K, \mathbf{W}_V \in \mathbb{R}^{D \times D}$ (Equation \ref{eq:method-qkv}):
\begin{equation}
    \mathbf{Q} = \mathbf{X} \cdot \mathbf{W}_Q, \quad \mathbf{K} = \mathbf{X} \cdot \mathbf{W}_K, \quad \mathbf{V} = \mathbf{X} \cdot \mathbf{W}_V
    \label{eq:method-qkv}
\end{equation}
from which scaled dot-product attention is obtained (Equation \ref{eq:method-attn}):
\begin{equation}
    \mathbf{O} = \mathbf{A} \cdot \mathbf{V}, \quad \mathbf{A} = \text{Softmax} \left( \frac{\mathbf{Q} \cdot \mathbf{K}^T}{\sqrt{D}} \right)
    \label{eq:method-attn}
\end{equation}
A trainable projection $h_\omega$ maps the visual features into the language embedding space as language-aligned visual tokens $\mathbf{H}_v$ (Equation \ref{eq:method-proj}):
\begin{equation}
    \mathbf{H}_v = h_\omega(\mathbf{Z}_v)
    \label{eq:method-proj}
\end{equation}
These tokens are concatenated with the tokenized instruction $\mathbf{H}_q$ and processed autoregressively by the language model $f_\phi$ to generate the response.

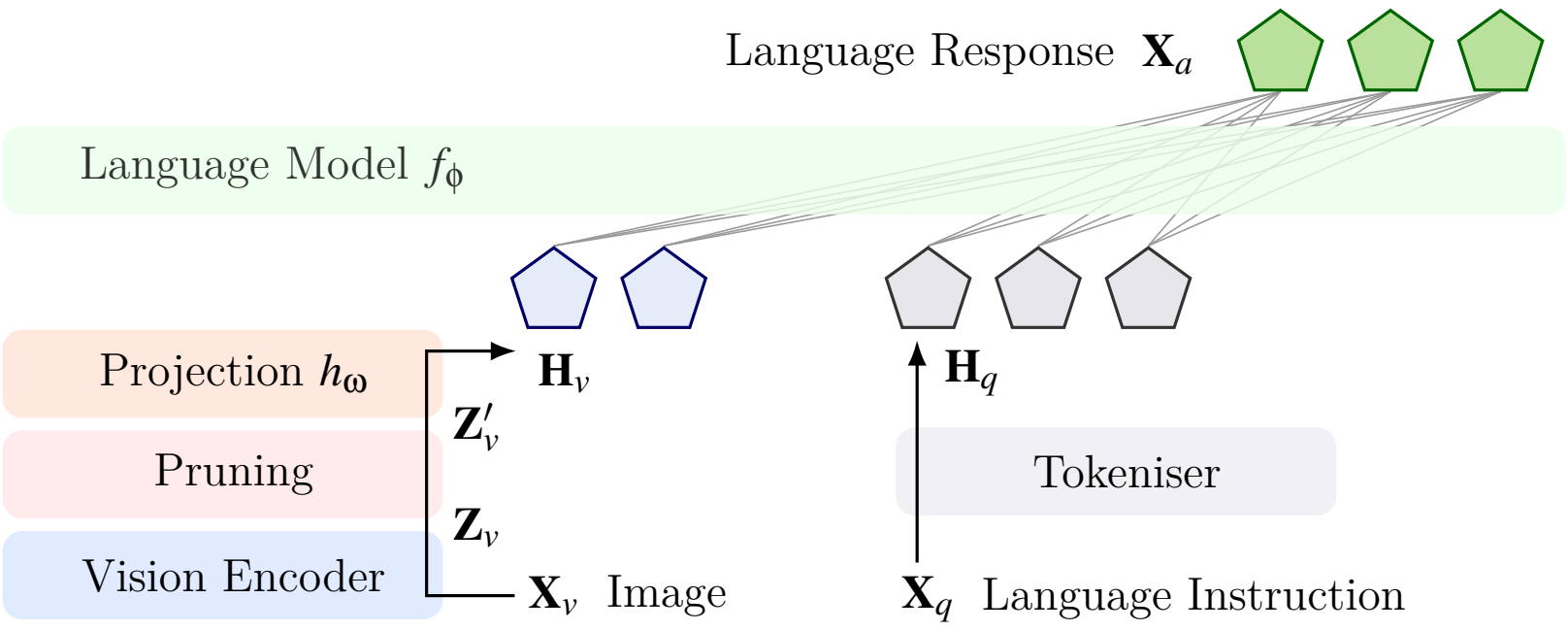
\begin{figure*}[!htbp]
    \centering
    \resizebox{0.68\linewidth}{!}{
	\begin{tikzpicture}[
	    node distance=1.5cm and 1cm,
	    token/.style={
	        regular polygon,
	        regular polygon sides=5,
	        shape border rotate=0,
	        draw=gray!80,
	        line width=0.8pt,
	        minimum size=0.8cm,
	        inner sep=0pt,
	        anchor=south
	    },
	    module/.style={
	        rectangle,
	        rounded corners=5pt,
	        minimum height=0.8cm,
	        align=center,
	        font=\large
	    },
	    mathlabel/.style={
	        font=\large\bfseries
	    },
	    textlabel/.style={
	        font=\large,
	        anchor=west
	    }
	]
		\definecolor{bgorange}{RGB}{255, 232, 222}
		\definecolor{bgblue}{RGB}{225, 235, 255}
		\definecolor{bggrey}{RGB}{240, 240, 245}
		\definecolor{bggreen}{RGB}{235, 255, 235}
		\definecolor{bgred}{RGB}{255, 235, 235}
		\definecolor{tokenblue}{RGB}{230, 235, 250}
		\definecolor{tokengrey}{RGB}{230, 230, 235}
		\definecolor{tokengreen}{RGB}{140, 205, 90}

		\node[module, fill=bgblue, minimum width=4cm] (vision) at (0,0) {\hspace{0.2cm}Vision Encoder};
		\node[module, fill=bgred, minimum width=4cm, anchor=south west] (uavlm) at ($(vision.north west) + (0, 0.1)$) {\hspace{0.2cm}Pruning};
		\node[module, fill=bgorange, minimum width=4cm, anchor=south west] (proj) at ($(uavlm.north west) + (0, 0.1)$) {\hspace{0.2cm}Projection $h_\omega$};

		\coordinate (start_hv) at (proj.north east);
		\foreach \i in {1,2} {
		    \node[token, fill=tokenblue, draw=blue!40!black] (hv_\i) at ($(start_hv) + (\i*1.0, 0)$) {};
		}

		\coordinate (start_hq) at ($(hv_2.south) + (1.4, 0)$);
		\foreach \i in {1,2,3} {
		    \node[token, fill=tokengrey, draw=gray!40!black] (hq_\i) at ($(start_hq) + (\i*1.0, 0)$) {};
		}

		\node[module, fill=bggrey, minimum width=4cm, anchor=south west] (tokeniser) at ($(hq_1.south) + (-0.3, -1.7)$) {\hspace{0.2cm}Tokeniser};

		\node[mathlabel] at ($(uavlm.east) + (0.3, -0.48)$) (zv_label) {$\mathbf{Z}_v$};
		\node[mathlabel] at ($(proj.east) + (0.3, -0.48)$) (zv_label) {$\mathbf{Z}'_v$};
		\node[mathlabel] at ($(hv_1.south) + (0.1, -0.4)$) (hv_label) {$\mathbf{H}_v$};
		\node[mathlabel] at ($(hq_1.south) + (0.4, -0.4)$) (hq_label) {$\mathbf{H}_q$};

		\node[mathlabel, below=2.12cm of hv_1] (xv_math) {$\mathbf{X}_v$};
		\node[textlabel] at (xv_math.east) {Image};

		\node[mathlabel, below=2.12cm of hq_1] (xq_math) {$\mathbf{X}_q$};
		\node[textlabel] at (xq_math.east) {Language Instruction};

		\draw[->, >=LaTeX, thick, color=black] (xv_math.west) -- ++(-0.8, 0) |- ($(hv_1.south) + (-0.34, -0.2)$);
		\draw[->, >=LaTeX, thick, color=black] ($(xq_math.north) + (-0.1, 0)$) -- ($(hq_1.south) + (-0.1, -0.1)$);

		\node[module, align=left, fill=bggreen, fill opacity=0.8, minimum width=14.2cm, text width=12.8cm, anchor=west] (llm) at ($(proj.north west) + (0, 1.44)$) {Language Model $f_\phi$};

		\coordinate (out_start) at ($(hq_3.north) + (0.2, 1.4)$);
		\foreach \i in {1,2,3} {
		    \node[token, fill=tokengreen, fill opacity=0.6, draw=green!40!black] (out_\i) at ($(out_start) + (\i*1.0, 0)$) {};
		}

		\node[mathlabel, left=0.3cm of out_1] (xa_math) {$\mathbf{X}_a$};
		\node[textlabel, anchor=east] at (xa_math.west) {Language Response};

		\begin{scope}[on background layer]
		    \foreach \o in {1,2,3} {
		        \foreach \i in {1,2} {
		            \draw[gray!80, thin] (hv_\i.north) -- (out_\o.south);
		        }
		        \foreach \j in {1,2,3} {
		            \draw[gray!80, thin] (hq_\j.north) -- (out_\o.south);
		        }
		    }
		\end{scope}
	\end{tikzpicture}}
   	\caption{UAVLM model architecture diagram.}
   	\label{fig:methods-uavlm-architecture}
\end{figure*}

Figure \ref{fig:methods-uavlm-architecture} shows the resulting UAVLM architecture. The pruning module takes the dense visual tokens $\mathbf{Z}_v$ produced by the vision encoder and reduces the sequence length, yielding a compressed representation $\mathbf{Z}'_v$ that is forwarded to the projection layer.

The pruning module operates in two successive stages. The primary stage performs the initial reduction by retaining the most relevant tokens, and the secondary stage reallocates a fraction of the retained budget to additional sampling. The secondary stage counteracts a structural artifact of the primary selection, where adjacent patches receive similar attention and are selected together. By breaking up these densely correlated clusters, it increases the diversity of the retained tokens.

\paragraph{Primary Ratio}
\label{sec:methods-architecture-pruning}
The primary stage ranks tokens by the \texttt{[CLS]} self-attention weights extracted from the penultimate encoder layer, chosen since the final layer's attention is uniformly dispersed and lacks spatial precision \cite{raghu2022vit}. The attention of the \texttt{[CLS]} token ($\mathbf{z}_{\texttt{[CLS]}} \in \mathbb{R}^{1 \times D}$) over the spatial patches ($\mathbf{Z}_v \in \mathbb{R}^{N \times D}$) follows the formulation in Equation \ref{eq:method-attn} (Equation \ref{eq:methods-pruning-primary-cls}):
\begin{equation}
    \begin{aligned}
        \mathbf{q}_{\texttt{[CLS]}} &= \mathbf{z}_{\texttt{[CLS]}} \cdot \mathbf{W}_Q, \quad \mathbf{K}_v = \mathbf{Z}_v \cdot \mathbf{W}_K, \\
        \mathbf{a}_{\texttt{[CLS]}} &= \text{Softmax} \left( \frac{\mathbf{q}_{\texttt{[CLS]}} \cdot \mathbf{K}_v^T}{\sqrt{D}} \right)
    \end{aligned}
    \label{eq:methods-pruning-primary-cls}
\end{equation}
The tokens are then sorted in descending order of attention. The primary ratio $p_1$ sets the fraction of tokens discarded, and a threshold $\tau$ retains the highest-scoring tokens that satisfy this budget (Equation \ref{eq:methods-pruning-primary-threshold}):
\begin{equation}
	\tau = \min \left\{ \tau \mid \left|\left\{ a \in \mathbf{a}_{\texttt{[CLS]}} \mid a \geq \tau \right\} \right| \leq N \times \left( 1 - p_1 \right) \right\}
	\label{eq:methods-pruning-primary-threshold}
\end{equation}
Consequently, tokens scoring at or above $\tau$ are retained, preserving the focal subjects of the scene at maximum fidelity (Equation \ref{eq:methods-pruning-primary-output}):
\begin{equation}
	\mathbf{Z}'_v = \left\{ z^i_v \in \mathbf{Z}_v \mid \mathbf{a}^i_{\texttt{[CLS]}} \geq \tau \right\}
	\label{eq:methods-pruning-primary-output}
\end{equation}

\begin{figure}[!htbp]
    \centering
   	\resizebox{0.8\linewidth}{!}{
	\begin{tikzpicture}[
	    node distance=1.5cm and 1cm,
	    token/.style={
	        regular polygon,
	        regular polygon sides=5,
	        shape border rotate=0,
	        line width=0.8pt,
	        minimum size=0.6cm,
	        inner sep=0pt,
	        anchor=south
	    },
	    attention/.style={
	        rectangle,
	        rounded corners=2pt,
	        line width=0.8pt,
	        minimum size=0.4cm,
	        align=center,
	        anchor=south
	    },
	    textlabel/.style={
	        font=\large,
	        anchor=west
	    }
	]
	    \definecolor{bgblue}{RGB}{225, 235, 255}
	    \definecolor{bgred}{RGB}{255, 235, 235}
	    \definecolor{tokenblue}{RGB}{230, 235, 250}
	    \definecolor{attentionblue}{RGB}{150, 155, 225}

	    \coordinate (start_zv) at (0,0);
	    \foreach \i in {1,2,3,4,5,6,7,8,9} {
	        \node[token, fill=tokenblue, draw=blue!40!black] (zv_\i) at ($(start_zv) + (0,\i*0.8)$) {};
	    }
	    \node[textlabel, below=0.3cm of zv_1] (zv_math) {$\mathbf{Z}_v$};
	    \node[textlabel] (zcls_math) at ($(zv_9.north) + (0.1,0.2)$) {$\mathbf{z}_{\texttt{[CLS]}}$};

	    \coordinate (start_av) at ($(start_zv) + (1,0.04)$);
	    \foreach \i/\j in {1/6,2/2,3/5,4/8,5/7,6/3,7/1,8/4} {
	        \node[attention, fill=attentionblue, fill opacity={1.1 - \j*0.1}, draw=blue!40!black] (av_\i) at ($(start_av) + (0,\i*0.8)$) {};
	    }
	    \node[textlabel, right=0.3cm of zv_math] (av_math) {$\mathbf{a}_{\texttt{[CLS]}}$};

	    \draw[->, >=LaTeX, thick, color=black] ($(zv_9.east) + (0.16,0.06)$) -- ++(0, 0) -| ($(av_8.north) + (0,0.12)$);

	    \coordinate (start_avs) at ($(start_zv) + (3.2,0.04)$);
	    \foreach \i in {1,2,3,4,5,6,7,8} {
	        \node[attention, fill=attentionblue, fill opacity={1.1 - \i*0.1}, draw=blue!40!black] (avs_\i) at ($(start_avs) + (0,\i*0.8)$) {};
	    }

	    \coordinate (start_zav) at ($(start_zv) + (4.2,0)$);
	    \foreach \i in {1,2,3,4,5,6,7,8} {
	        \node[token, fill=tokenblue, draw=blue!40!black] (zav_\i) at ($(start_zav) + (0,\i*0.8)$) {};
	    }
	    \draw[->, >=LaTeX, thick, color=black] ($(av_4.north)!0.5!(av_5.south) + (0.32,0)$) -- ($(av_4.north)!0.5!(av_5.south) + (1.84,0)$);
	    \node[textlabel] at ($(av_5.south) + (0.48,0.2)$) {Sort};

	    \coordinate (start_zpv) at ($(start_zav) + (1.6,0)$);
	    \foreach \i in {1,2,3,4} {
	        \node[token, fill=tokenblue, draw=blue!40!black] (zpv_\i) at ($(start_zpv) + (0,\i*0.8)$) {};
	    }
	    \node[textlabel, below=0.3cm of zpv_1] (zpv_math) {$\mathbf{Z}'_v$};

	    \foreach \i in {1,2,3} {
	        \draw[->, >=LaTeX, thick, color=black] ($(zav_\i.east) + (0.1,0)$) -- ($(zpv_\i.west) + (-0.1,0)$);
	    }
	    \draw[->, >=LaTeX, thick, color=black] ($(zav_6.east) + (0.1,0)$) -- ++(0.48, 0) |- ($(zpv_4.west) + (-0.1,0)$);

	    \draw[-, >=LaTeX, thick, color=black] ($(zpv_1.south) + (0,-0.1)$) -- ++(0.48, 0) |- ($(zpv_3.north)!0.5!(zpv_4.south)$);
	    \draw[-, >=LaTeX, thick, color=black] ($(zpv_3.north)!0.5!(zpv_4.south)$) -- ++(0.48, 0) |- ($(zpv_4.north) + (0,0.1)$);

	    \node[textlabel, right=0.3cm of zpv_2] (p12_math) {$\mathbf{Z}_1$};
	    \node[textlabel, right=0.3cm of zpv_4] (p2_math) {$\mathbf{Z}_2$};
	\end{tikzpicture}}
   	\caption{Example of the UAVLM token pruning process ($p_1 = 50\%$ \& $p_2 = 25\%$).}
   	\label{fig:methods-uavlm-pruning}
\end{figure}
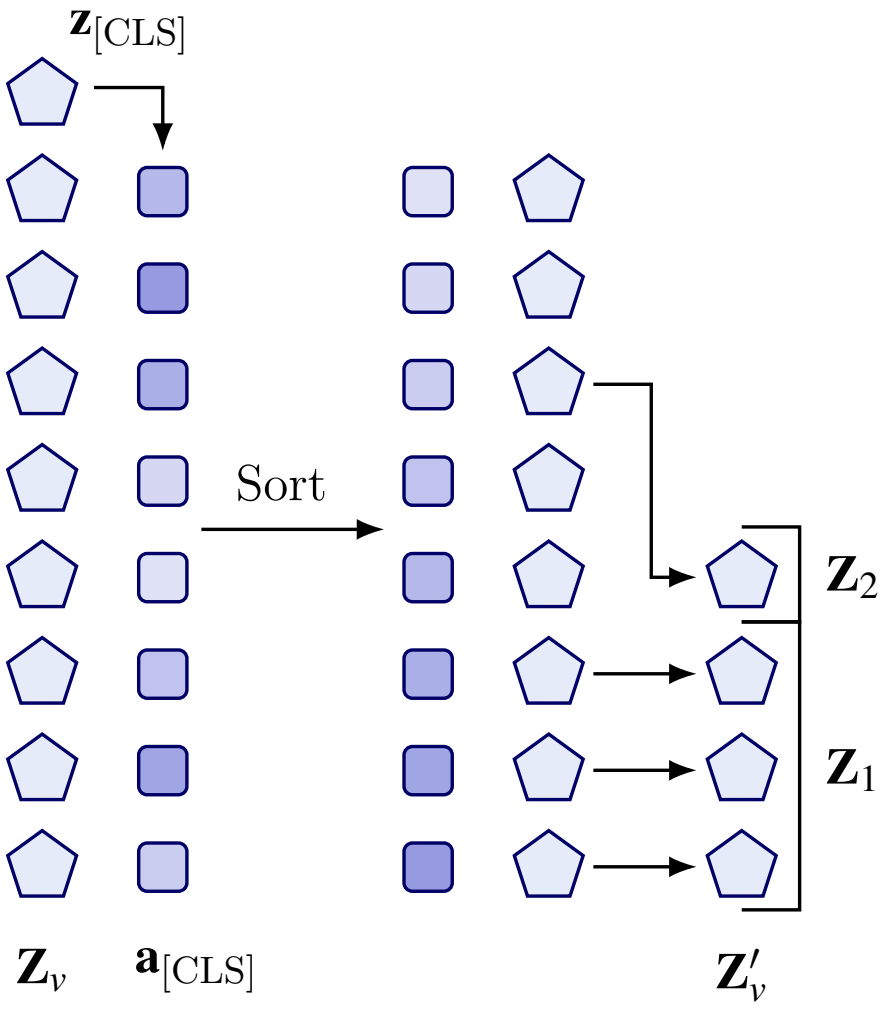

\paragraph{Secondary Ratio}
The secondary stage reallocates part of the retained budget to tokens sampled uniformly from those the primary stage discarded, introducing diversity to counteract clustering. For this secondary stage, we formulated two distinct selection mechanisms: a redundancy-based strategy and a randomness-based strategy. The formulation below describes the stochastic randomness-based approach, followed by the mechanics of the alternative redundancy-based strategy. Given the initial length $N$, the retained budget is $k = \lfloor N \times (1 - p_1) \rfloor$. The secondary ratio $p_2$ sets the fraction of this budget filled by random sampling, splitting it into a random subset of size $k_2$ and a focal subset of size $k_1$ (Equation \ref{eq:methods-pruning-secondary-budgets}). For example, an initial sequence of $100$ tokens with $p_1 = 0.80$ retains $20$ tokens, of which $p_2 = 0.25$ assigns $5$ to random selection and $15$ to \texttt{[CLS]} attention.
\begin{equation}
    k_2 = \lfloor k \times p_2 \rfloor, \quad k_1 = k - k_2
    \label{eq:methods-pruning-secondary-budgets}
\end{equation}
A focal threshold $\tau_1$ is then set to satisfy the adjusted budget $k_1$ (Equation \ref{eq:methods-pruning-secondary-threshold}):
\begin{equation}
	\tau_1 = \min \left\{ \tau \mid \left|\left\{ a \in \mathbf{a}_{\texttt{[CLS]}} \mid a \geq \tau \right\} \right| \leq k_1 \right\}
	\label{eq:methods-pruning-secondary-threshold}
\end{equation}
The deterministic focal subset $\mathbf{Z}_1$ is extracted with this threshold, and the secondary subset $\mathbf{Z}_2$ is sampled uniformly without replacement from the remaining candidate pool $\mathbf{C} = \mathbf{Z}_v \setminus \mathbf{Z}_1$ (Equation \ref{eq:methods-pruning-secondary-subsets}):
\begin{equation}
	\mathbf{Z}_1 = \left\{ z^i_v \in \mathbf{Z}_v \mid \mathbf{a}^i_{\texttt{[CLS]}} \geq \tau_1 \right\}, \quad \mathbf{Z}_2 \sim \mathcal{U}(\mathbf{C}, \, k_2)
	\label{eq:methods-pruning-secondary-subsets}
\end{equation}
where $\mathcal{U}(\mathbf{S}, n)$ samples $n$ distinct elements from $\mathbf{S}$. The final pruned representation is the union of the two disjoint subsets (Equation \ref{eq:methods-pruning-secondary-output}):
\begin{equation}
	\mathbf{Z}'_v = \mathbf{Z}_1 \cup \mathbf{Z}_2
	\label{eq:methods-pruning-secondary-output}
\end{equation}
Figure \ref{fig:methods-uavlm-pruning} illustrates the complete process for $p_1 = 0.50$ and $p_2 = 0.25$, reducing eight patches to four retained tokens, namely three focal tokens and one randomly sampled token.

\paragraph{Redundancy-Based Strategy} Unlike the randomness-based strategy, which populates the secondary subset through uniform sampling, the redundancy-based strategy identifies the $k_2$ most semantically diverse tokens from $\mathbf{C}$ by iteratively eliminating the most redundant visual patches based on pairwise cosine similarity. This iterative elimination process is based on the bipartite similarity matching mechanism introduced by VisPruner \cite{zhang2025fastervlm}. Before the iterative process, all token representations in $\mathbf{C}$ are $\ell_2$-normalized, so the dot product between any two vectors directly yields their cosine similarity. At each iteration, the current pool $\mathbf{C}$ is partitioned into two disjoint sets by alternating index, yielding $\mathbf{A} = \{c_1, \, c_3, \, c_5, \, \dots\}$ and $\mathbf{B} = \{c_2, \, c_4, \, c_6, \, \dots\}$. A scalar redundancy score is derived for each token $\mathbf{a}_i \in \mathbf{A}$ by computing the maximum cosine similarity to any token $\mathbf{b}_j \in \mathbf{B}$ (Equation \ref{eq:methods-pruning-redundancy}):
\begin{equation}
	s_i = \max_j \, \mathbf{a}_i \cdot \mathbf{b}_j
	\label{eq:methods-pruning-redundancy}
\end{equation}
The $r$ tokens with the highest scores are deemed redundant and removed, where $r = \min(8, \, |\mathbf{C}| - k_2)$ bounds the elimination rate per iteration. This bipartite elimination process is repeated until the candidate pool has been reduced to exactly $k_2$ tokens, which then constitute the secondary subset $\mathbf{Z}_2 = \mathbf{C}$. While this iterative elimination process produces a secondary subset with greater semantic diversity than uniform random sampling, it introduces additional computational overhead due to  repeated pairwise similarity computations.

The reduced representation $\mathbf{Z}'_v$ is projected by $h_\omega$ into language-aligned tokens $\mathbf{H}'_v$, which are concatenated with the instruction tokens $\mathbf{H}_q$ and passed to the language model $f_\phi$ to generate the response $\mathbf{X}_a$ (Equation \ref{eq:methods-pruning-output}):
\begin{equation}
	\mathbf{X}_a = f_\phi \left( \left[ \mathbf{H}'_v; \, \mathbf{H}_q \right] \right), \quad \mathbf{H}'_v = h_\omega(\mathbf{Z}'_v)
	\label{eq:methods-pruning-output}
\end{equation}

\paragraph{Implementation}
\label{sec:methods-architecture-implementation}
The UAVLM architecture was implemented in Python 3.10 as a direct extension of the official LLaVA and LLaVA-NeXT codebases. The forward passes of the CLIP and MobileCLIP vision encoders were modified to return the self-attention weights of the penultimate transformer block, exposing the \texttt{[CLS]} token's spatial attention map. A custom module injected between the vision encoder and the projection layer intercepts the visual features, evaluates these attention scores, and applies the hybrid selection to the encoder output, so that only the selected tokens are passed to the language model. By extending the established PyTorch codebases directly, the implementation supports all three evaluated variants without modifying model weights or retraining.

\section{\uppercase{Experimental Setup}}
\label{sec:experimental-setup}
The experimental setup comprises a quantitative evaluation on standard multimodal benchmarks and a qualitative evaluation on real UAV imagery.

\subsection{Quantitative Analysis}
\label{sec:methods-quantitative}
\paragraph{Benchmarks} UAVLM is evaluated on six image benchmarks spanning visual question answering and multimodal reasoning: TextVQA \cite{singh2019textvqa} (reading text in images), GQA \cite{hudson2019gqa} (compositional reasoning), ScienceQA \cite{lu2022scienceqa} (multimodal scientific reasoning), MME \cite{fu2024mme} (perception and cognition over 14 subtasks), POPE \cite{li2023pope} (object-hallucination probing), and MME-RealWorld \cite{zhang2025mmerealworld} (high-resolution real-world imagery, a deliberately difficult benchmark). This work focuses on image-based benchmarks to isolate and rigorously measure the precise spatial token-reduction and accuracy trade-offs, thereby avoiding the confounding variables introduced by temporal aggregation.

\paragraph{Metrics} Latency is measured end-to-end per sample as the wall-clock time of the complete generation call, comprising vision encoding, pruning, projection, language-model prefill, and answer decoding. As the benchmark answers are short (single words, answer options, or yes/no), decoding contributes only a few tokens per sample. The median latency per benchmark is reported, averaged across benchmarks. Accuracy follows each benchmark's standard metric: exact match (TextVQA, GQA, ScienceQA), perception and cognition scores (MME), accuracy/precision/recall/F1 (POPE), and weighted and unweighted average accuracy (MME-RealWorld). For cross-benchmark comparison, an average accuracy is reported per configuration as the mean of the normalized benchmark accuracies.

\paragraph{Procedure} Each model is evaluated on every benchmark under a full-factorial grid over the primary and secondary pruning ratios, in combination with both secondary strategies (randomness-based and redundancy-based), alongside a vanilla baseline. Table \ref{tab:methods-quantitative-experiment-runs} lists the tested values. Due to computational constraints, each configuration is run once with a fixed seed for reproducibility, prioritizing full-grid coverage over repeated replication. Thus, configurations using the stochastic secondary sampling reflect a single sample. Evaluation uses the \texttt{lmms-eval} library \cite{zhang2024lmmseval} with greedy decoding, a batch size of one, and half-precision (FP16) weights.

\begin{table}[!htbp]
	\centering
	\caption{Tested parameter values for the quantitative analysis.}
	\label{tab:methods-quantitative-experiment-runs}
	\resizebox{\columnwidth}{!}{
	\begin{tabular}{c|c|c}
		\toprule
		\textbf{Parameter} & \textbf{Values} & \textbf{Count} \\
		\hline
		\multirow{2}{*}{Models} & LLaVA-1.5, LLaVA-NeXT, & \multirow{2}{*}{$n_{\text{models}} = 3$} \\
		 & LLaVA-FastViTHD & \\
		\multirow{2}{*}{Tasks} & TextVQA, GQA, ScienceQA, & \multirow{2}{*}{$n_{\text{tasks}} = 6$} \\
		 & MME, POPE, MME-RealWorld & \\
		Primary ratios & 50\%, 75\%, 90\% & $n_{\text{primary\_ratios}} = 3$ \\
		Secondary ratios & 0\%, 25\%, 75\% & $n_{\text{secondary\_ratios}} = 3$ \\
		\bottomrule
	\end{tabular}}
\end{table}


All experimental runs were conducted on a high-performance computing cluster (HPC) using an NVIDIA V100 GPU with 32GB of allocated RAM. Because real-world UAVs rely on resource-constrained edge devices, the reported latencies reflect the relative savings from pruning rather than absolute onboard performance.

\subsection{Qualitative Analysis}
\label{sec:methods-qualitative}
\begin{figure}[!htbp]
    \centering
   	\includegraphics[width=\linewidth]{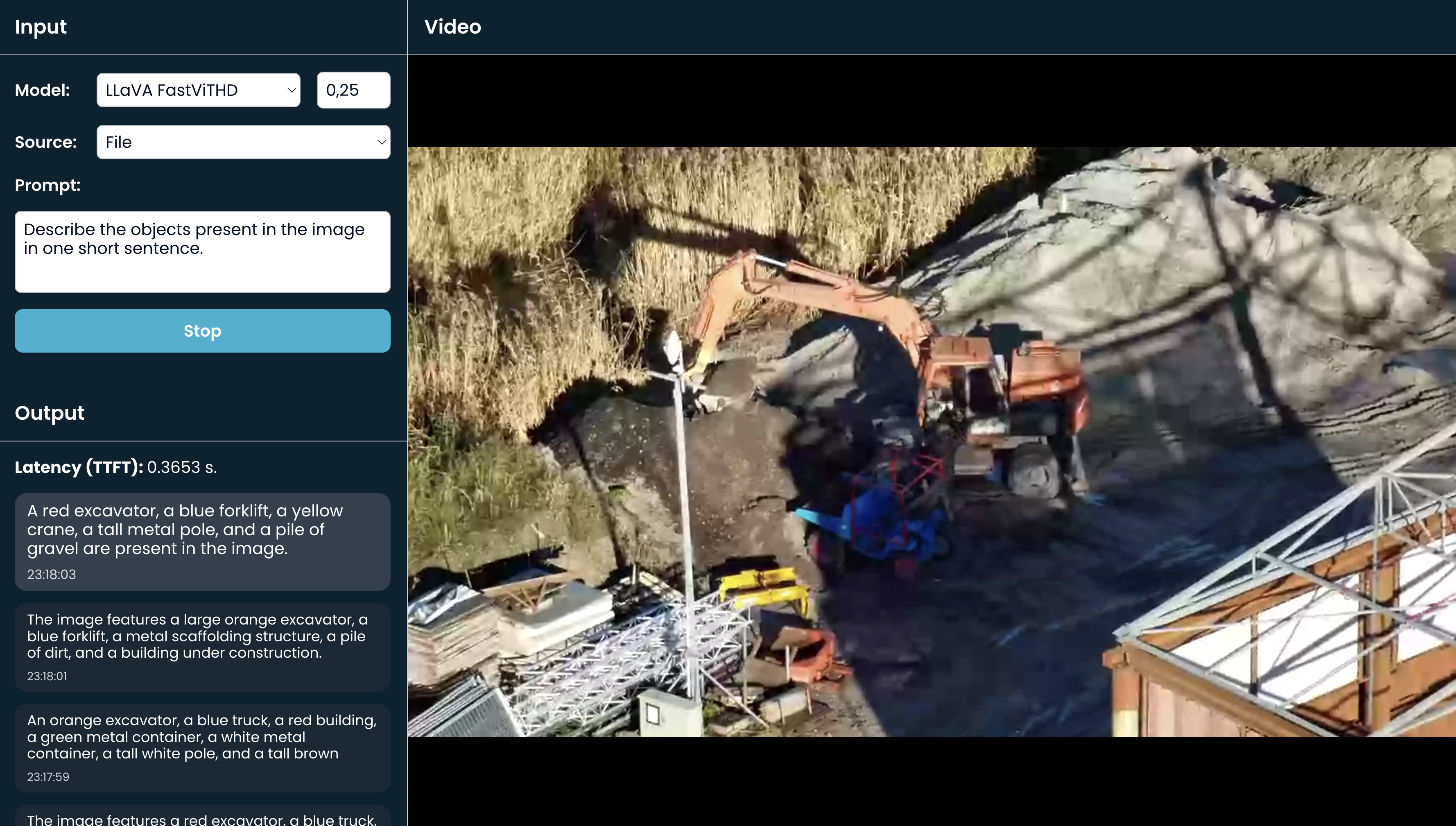}
   	\caption{UAVLM demo program running LLaVA-FastViTHD on the worksite video.}
   	\label{fig:methods-demo-output}
\end{figure}

To assess real-time viability on UAV imagery, for which no suitable benchmark exists, we constructed an interactive demo program to run the pruned models on aerial video and report the generated description and time-to-first-token (TTFT) for each processed frame (Figure \ref{fig:methods-demo-output}). The program can process live imagery, but we operated it retrospectively on pre-recorded footage for this evaluation.

\begin{figure}[!htbp]
	\centering
	\begin{subfigure}[b]{0.48\linewidth}
		\centering
		\includegraphics[width=\linewidth]{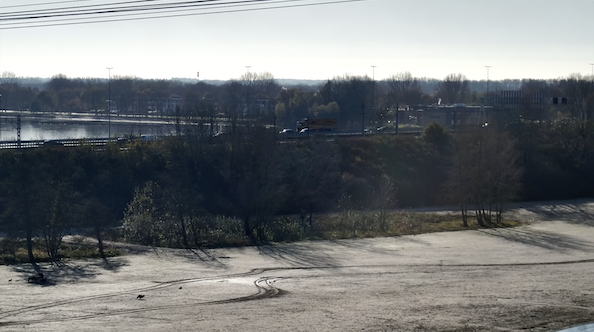}
		\caption{Still from the beach video.}
		\label{fig:methods-demo-imagery-beach}
	\end{subfigure}
	\hfill
	\begin{subfigure}[b]{0.48\linewidth}
		\centering
		\includegraphics[width=\linewidth]{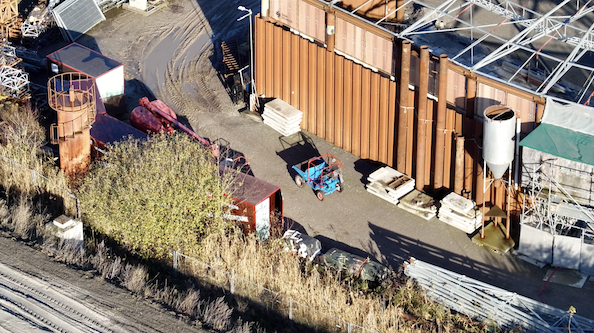}
		\caption{Still from the worksite video.}
		\label{fig:methods-demo-imagery-worksite}
	\end{subfigure}
	\caption{Stills taken from the collected aerial imagery.}
	\label{fig:methods-demo-imagery}
\end{figure}

Two clips were captured with a DJI M30 UAV in 4K and downscaled to HD: a 10-second beach scene, showing a dog and a bird against a highway backdrop, and a 40-second worksite scene, following a worker between construction vehicles amid dense visual clutter (Figure \ref{fig:methods-demo-imagery}).

Each model was run at primary ratios of 50\%, 75\%, and 90\% with the randomness-based secondary ratio fixed at 25\%, against a vanilla baseline, using the prompt ``Describe the objects present in the image in one short sentence.'' Latency is the median TTFT across all processed frames, measured from frame receipt to the first generated output and thus including preprocessing, encoding, pruning, and prefill. Accuracy is scored on a three-point rubric, namely Low (hallucinated or incorrect, omitting critical detail), Moderate (correct but missing specific context), and High (accurate and comprehensive), assigned per configuration by three human evaluators who scored the outputs independently and blind to the model and pruning configuration, with the final score determined by majority vote.

\section{\uppercase{Results}}
\label{sec:results}
The UAVLM evaluation results follow the experimental procedures described in Sections \ref{sec:methods-quantitative} and \ref{sec:methods-qualitative}.

\subsection{Quantitative Results}
\label{sec:results-quantitative}
Table \ref{tab:results-quantitative-baseline} reports the baseline performance of each model under its vanilla architecture, and Table \ref{tab:results-quantitative-random} reports the UAVLM results across all primary and secondary ratio configurations using the randomness-based secondary strategy. In the tables, the primary ratio is reported as the reduction ratio, denoting the percentage of visual tokens discarded, and the secondary ratio as the random ratio. A random ratio of 0\% corresponds to pure attention-based (top-$k$) selection. At baseline, LLaVA-FastViTHD achieved the highest average accuracy at 70.7\% while operating on the smallest visual sequence of 256 tokens and a latency of 0.2140 seconds. LLaVA-NeXT was second at 66.2\% but used 2880 tokens and recorded the highest latency at 0.5227 seconds, whereas LLaVA-1.5 was lowest at 60.4\% with 576 tokens and the lowest latency at 0.2093 seconds. Across individual benchmarks, LLaVA-FastViTHD recorded the highest score on every metric except POPE accuracy, POPE precision, and MME-RealWorld, where LLaVA-NeXT led.

\paragraph{LLaVA-1.5}
With 576 baseline tokens, LLaVA-1.5 degraded gracefully as pruning increased. At primary ratios of 50\% and 75\% (288 and 144 tokens), it retained 99.0\% and 96.9\% of its baseline accuracy while reducing latency by 31.9\% and 42.9\%, respectively. Even at the most aggressive primary ratio of 90\% (58 tokens), its average accuracy fell only to 56.1\% from 60.4\%, retaining 92.9\% of the baseline, while latency dropped by 50.2\% to 0.1042 seconds.

\paragraph{LLaVA-NeXT}
Starting from the largest baseline of 2880 tokens, LLaVA-NeXT exhibited the largest absolute latency reductions. At primary ratios of 50\% and 75\% (1440 and 720 tokens), it retained 99.8\% and 98.3\% of its baseline accuracy while reducing latency by 29.8\% and 52.7\%, respectively. At a primary ratio of 90\% (288 tokens), it retained 93.7\% of its baseline accuracy (62.0\% from 66.2\%) while cutting latency by 67.2\%, from 0.5227 to 0.1712 seconds, the largest latency gain of any model.

\paragraph{LLaVA-FastViTHD}
Operating from the smallest baseline of 256 tokens, LLaVA-FastViTHD was the most sensitive to pruning. At primary ratios of 50\% and 75\% (128 and 64 tokens), it retained only 92.2\% and 84.6\% of its baseline accuracy, with latency reductions of 19.6\% and 28.6\%. At a primary ratio of 90\% (26 tokens) its average accuracy fell to 53.2\% from 70.7\%, retaining only 75.2\% of the baseline. Its latency gains were correspondingly modest and varied non-monotonically across ratios.

\bigskip

Across models, the benefit of pruning scaled with the baseline token count: models that emitted more tokens carried more redundancy and tolerated more aggressive reduction, so LLaVA-1.5 and LLaVA-NeXT retained over 92\% of their accuracy at 90\% pruning while the compact LLaVA-FastViTHD retained 75.2\%. Pruning also converged the models toward a similar low-latency regime, narrowing the latency spread from 0.2093--0.5227 seconds at baseline to 0.1042--0.1712 seconds at a 90\% primary ratio. The secondary ratio had only a limited, model-dependent effect on accuracy: higher random ratios slightly reduced accuracy for LLaVA-1.5 and LLaVA-NeXT, most visibly under aggressive pruning, but slightly improved it for the compact LLaVA-FastViTHD. It had no systematic effect on latency, as it leaves the number of retained tokens unchanged. Overall, the primary CLS-attention selection already captures most of the relevant tokens. ScienceQA was the most stable benchmark across all models, whereas TextVQA was consistently the most affected, falling to 21.9\% for LLaVA-FastViTHD at the most aggressive configuration from 75.3\% at baseline.

\paragraph{Redundancy-Based Strategy} Across all three models, the redundancy-based secondary strategy at a ratio of 25\% maintained or improved accuracy relative to the pure attention-based selection at 0\% (Table \ref{tab:results-quantitative-random}), with the largest gains observed for LLaVA-FastViTHD, whose average accuracy increased from 65.2\% to 68.6\% at a primary ratio of 50\%, with TextVQA rising from 53.7\% to 70.5\%. At a secondary ratio of 75\%, the accuracy decreased below the 0\% baseline in every case, with TextVQA being the most sensitive benchmark and ScienceQA the most stable, consistent with the randomness-based results. Latency increased by a secondary ratio of 25\% across all models and primary ratios, with the largest relative increase for LLaVA-NeXT at a primary ratio of 50\% (31.6\%). Consequently, the redundancy-based strategy produced higher latency than the equivalent configurations using the randomness-based approach, where the secondary ratio had no significant effect on latency.

\begin{table*}[!htbp]
	\centering
	\caption{Baseline quantitative benchmarking results, based on vanilla model architectures.}
	\label{tab:results-quantitative-baseline}
	\resizebox{\linewidth}{!}{
	\begin{tabular}{c|c|c|c|c|c|cc|cccc|c|c|c}
	\toprule
	\multirow{2}{*}{\textbf{Row}} & \multirow{2}{*}{\textbf{Model}} & \multirow{2}{*}{\textbf{Reduction Ratio}} & \multicolumn{1}{c|}{\textbf{TextVQA}} & \multicolumn{1}{c|}{\textbf{GQA}} & \multicolumn{1}{c|}{\textbf{ScienceQA}} & \multicolumn{2}{c|}{\textbf{MME}} & \multicolumn{4}{c|}{\textbf{POPE}} & \multicolumn{1}{c|}{\textbf{MME-RealWorld}} & \multirow{2}{*}{\textbf{Average $\uparrow$}} & \multirow{2}{*}{\textbf{Latency (s) $\downarrow$}} \\
	 &  &  & Accuracy & Accuracy & Accuracy & Cognition & Perception & Accuracy & Precision & Recall & F1-Score & Accuracy &  &  \\
	\hline
    1 & \multirow{1}{*}{\textbf{LLaVA-1.5}} & 0\% (576) & 46.0 & 62.0 & 65.8 & 348 & 1508 & 87.0 & 93.8 & 79.1 & 85.9 & 26.5 & 60.4 & \textbf{0.2093} \\
        \hline
    2 & \multirow{1}{*}{\textbf{LLaVA-NeXT}} & 0\% (2880) & 64.8 & 64.2 & 72.7 & 332 & 1519 & \textbf{87.6} & \textbf{95.7} & 78.8 & 86.5 & \textbf{31.6} & 66.2 & 0.5227 \\
        \hline
    3 & \multirow{1}{*}{\textbf{LLaVA-FastViTHD}} & 0\% (256) & \textbf{75.3} & \textbf{64.5} & \textbf{90.3} & \textbf{504} & \textbf{1544} & 87.0 & 95.4 & \textbf{79.7} & \textbf{86.9} & 30.0 & \textbf{70.7} & 0.2140 \\
	\bottomrule
	\end{tabular}}
\end{table*}

\begin{table*}[!htbp]
	\centering
	\caption{Quantitative benchmarking results with the UAVLM architecture applied, based on the randomness-based secondary strategy.}
	\label{tab:results-quantitative-random}
	\resizebox{\linewidth}{!}{
	\begin{tabular}{c|c|c|c|c|c|c|cc|cccc|c|c|c}
	\toprule
	\multirow{2}{*}{\textbf{Row}} & \multirow{2}{*}{\textbf{Model}} & \multirow{2}{*}{\textbf{Reduction Ratio}} & \multirow{2}{*}{\textbf{Random Ratio}} & \multicolumn{1}{c|}{\textbf{TextVQA}} & \multicolumn{1}{c|}{\textbf{GQA}} & \multicolumn{1}{c|}{\textbf{ScienceQA}} & \multicolumn{2}{c|}{\textbf{MME}} & \multicolumn{4}{c|}{\textbf{POPE}} & \multicolumn{1}{c|}{\textbf{MME-RealWorld}} & \multirow{2}{*}{\textbf{Average $\uparrow$}} & \multirow{2}{*}{\textbf{Latency (s) $\downarrow$}} \\
	 &  &  &  & Accuracy & Accuracy & Accuracy & Cognition & Perception & Accuracy & Precision & Recall & F1-Score & Accuracy &  &  \\
	\hline
    1 & \multirow{9}{*}{\textbf{LLaVA-1.5}} & \multirow{3}{*}{50\% (288)} & 0\% & 45.7 & 60.7 & 65.3 & 328 & 1473 & 87.2 & 93.0 & \textbf{80.4} & 86.2 & 26.4 & 59.8 & 0.1425 \\
    2 &  &  & 25\% & 45.1 & 60.6 & 65.5 & 317 & 1473 & 86.9 & 93.0 & 80.0 & 86.0 & 26.4 & 59.7 & 0.1426 \\
    3 &  &  & 75\% & 44.3 & 60.2 & 65.4 & 325 & 1460 & 86.4 & 93.3 & 78.5 & 85.3 & 26.4 & 59.3 & 0.1433 \\
    \cline{3-16}4 &  & \multirow{3}{*}{75\% (144)} & 0\% & 44.3 & 58.4 & 65.1 & 323 & 1435 & 85.0 & 93.4 & 75.3 & 83.4 & 26.2 & 58.5 & 0.1195 \\
    5 &  &  & 25\% & 44.3 & 58.1 & 65.5 & 332 & 1449 & 85.1 & 93.8 & 75.1 & 83.4 & 26.3 & 58.6 & 0.1195 \\
    6 &  &  & 75\% & 41.6 & 58.2 & 65.6 & 320 & 1383 & 84.7 & 94.0 & 74.1 & 82.9 & 26.3 & 57.6 & 0.1195 \\
    \cline{3-16}7 &  & \multirow{3}{*}{90\% (58)} & 0\% & 42.5 & 54.9 & 65.4 & 292 & 1355 & 79.7 & 94.6 & 63.1 & 75.7 & 26.2 & 56.1 & \textbf{0.1042} \\
    8 &  &  & 25\% & 40.8 & 55.3 & 65.6 & 304 & 1317 & 79.8 & 94.9 & 63.0 & 75.7 & 26.2 & 55.6 & 0.1064 \\
    9 &  &  & 75\% & 35.6 & 54.9 & 65.1 & 302 & 1276 & 79.4 & 95.0 & 62.1 & 75.1 & 26.3 & 54.2 & 0.1046 \\
    \hline
    10 & \multirow{9}{*}{\textbf{LLaVA-NeXT}} & \multirow{3}{*}{50\% (1440)} & 0\% & 64.0 & 64.2 & 72.2 & 304 & \textbf{1538} & \textbf{88.1} & 95.9 & 79.6 & \textbf{87.0} & 31.3 & \textbf{66.1} & 0.3667 \\
    11 &  &  & 25\% & \textbf{64.2} & \textbf{64.3} & 72.1 & 307 & 1514 & 87.9 & 95.7 & 79.3 & 86.8 & 31.3 & 65.9 & 0.3568 \\
    12 &  &  & 75\% & 63.3 & 64.2 & 72.2 & 314 & 1515 & 87.9 & 96.0 & 79.2 & 86.8 & 31.6 & 65.8 & 0.3252 \\
    \cline{3-16}13 &  & \multirow{3}{*}{75\% (720)} & 0\% & 62.7 & 62.4 & 71.6 & 296 & 1511 & 87.5 & 96.3 & 78.0 & 86.2 & 30.6 & 65.1 & 0.2471 \\
    14 &  &  & 25\% & 62.2 & 62.4 & 71.5 & 285 & 1512 & 87.7 & 96.3 & 78.4 & 86.4 & 30.9 & 65.0 & 0.2448 \\
    15 &  &  & 75\% & 59.7 & 62.6 & 71.5 & 291 & 1471 & 86.7 & 96.5 & 76.2 & 85.2 & 30.6 & 64.1 & 0.2413 \\
    \cline{3-16}16 &  & \multirow{3}{*}{90\% (288)} & 0\% & 57.9 & 58.7 & 71.1 & 300 & 1402 & 84.5 & 95.6 & 72.4 & 82.4 & 29.7 & 62.0 & 0.1712 \\
    17 &  &  & 25\% & 57.7 & 59.0 & 71.4 & 295 & 1382 & 84.1 & 95.4 & 71.6 & 81.8 & 29.5 & 61.8 & 0.1698 \\
    18 &  &  & 75\% & 50.1 & 58.6 & 72.0 & 285 & 1346 & 82.9 & 96.7 & 68.0 & 79.9 & 29.0 & 60.0 & 0.1684 \\
    \hline
    19 & \multirow{9}{*}{\textbf{LLaVA-FastViTHD}} & \multirow{3}{*}{50\% (128)} & 0\% & 53.7 & 60.7 & \textbf{86.7} & 399 & 1439 & 85.9 & 95.9 & 75.6 & 84.5 & 32.5 & 65.2 & 0.1720 \\
    20 &  &  & 25\% & 53.0 & 60.9 & 85.9 & \textbf{423} & 1443 & 85.9 & 96.2 & 75.3 & 84.5 & 32.9 & 65.1 & 0.1715 \\
    21 &  &  & 75\% & 52.3 & 61.1 & 86.5 & 386 & 1432 & 86.0 & 95.7 & 76.0 & 84.8 & 34.7 & 65.4 & 0.1672 \\
    \cline{3-16}22 &  & \multirow{3}{*}{75\% (64)} & 0\% & 35.7 & 57.1 & 83.3 & 347 & 1305 & 83.0 & 96.6 & 68.8 & 80.4 & 34.4 & 59.8 & 0.1527 \\
    23 &  &  & 25\% & 35.8 & 57.4 & 84.0 & 370 & 1322 & 83.2 & 96.4 & 69.4 & 80.7 & 34.5 & 60.2 & 0.1523 \\
    24 &  &  & 75\% & 35.8 & 57.3 & 84.3 & 351 & 1331 & 82.8 & 96.0 & 68.9 & 80.2 & \textbf{34.8} & 60.3 & 0.1525 \\
    \cline{3-16}25 &  & \multirow{3}{*}{90\% (26)} & 0\% & 21.9 & 52.8 & 83.1 & 300 & 1099 & 77.0 & \textbf{97.1} & 55.6 & 70.7 & 29.7 & 53.2 & 0.1587 \\
    26 &  &  & 25\% & 22.2 & 52.9 & 83.0 & 311 & 1134 & 76.7 & 96.5 & 55.5 & 70.4 & 30.0 & 53.6 & 0.1581 \\
    27 &  &  & 75\% & 23.2 & 53.1 & 82.4 & 358 & 1099 & 76.8 & 96.2 & 55.9 & 70.7 & 30.2 & 53.4 & 0.1534 \\
	\bottomrule
	\end{tabular}}
\end{table*}

\subsection{Qualitative Results}
\label{sec:results-qualitative}
The qualitative evaluation assessed each model on two aerial video sequences (Beach and Worksite) across the accuracy and latency dimensions, using the randomness-based secondary strategy. Table \ref{tab:results-qualitative-baseline} reports the baseline results under the vanilla architectures, and Table \ref{tab:results-qualitative-random} reports the results under the UAVLM architecture. The number of frames processed ranged from 13 to 18 at baseline and 11 to 21 under pruning out of 287 for the beach video, and from 44 to 73 at baseline and 43 to 70 under pruning out of 1200 for the worksite video.

\paragraph{LLaVA-1.5}
LLaVA-1.5 produced the strongest descriptions at baseline while recording the lowest median TTFT, scoring Moderate on the beach video (capturing the highway, traffic, and body of water, and occasionally the distant dog and bird) and High on the worksite video, where it generated specific equipment types and detected the worker (e.g., `A construction site with a building under construction, a truck, a tractor, and some workers.'). Under pruning, its median TTFT remained below 0.10 seconds, and accuracy was preserved up to a primary ratio of 75\%, with the worksite video declining to Moderate only at 90\%.

\paragraph{LLaVA-NeXT}
LLaVA-NeXT recorded the highest median TTFT and the tersest output at baseline, scoring Low on the beach video and Moderate on the worksite video, where most descriptions were generic and repetitive. The terse beach behavior persisted under pruning. On the worksite video, accuracy dipped to Low at a primary ratio of 50\% but returned to Moderate at 75\% and 90\%, where a notably higher proportion of unique descriptions and person detections emerged (e.g., `The image shows a construction site with a red tractor, a blue crane, and a pile of construction materials.').

\paragraph{LLaVA-FastViTHD}
LLaVA-FastViTHD recorded a median TTFT between the other two models and produced detailed, color-rich descriptions, but it consistently misidentified the beach sand as snow and introduced train hallucinations, holding it to Moderate on the beach video (e.g., `The image features a snowy landscape with tire tracks, a train, a bridge, trees, and a distant tower.'). It scored High on the worksite video, generating the richest color and equipment descriptions of the three models. These behaviors persisted under pruning: the beach video remained Moderate, while the worksite video stayed High at a primary ratio of 50\% but declined to Moderate at 75\% and 90\%, losing its color-specific detail.

\bigskip

Across all three models, the accuracy scores were primarily determined by the model-video combination rather than by the UAVLM pruning configuration. LLaVA-1.5 and LLaVA-FastViTHD maintained their baseline accuracy levels up to a primary ratio of 75\%, with degradation observed primarily at 90\%. LLaVA-NeXT was the only model where increased pruning corresponded to improved accuracy on the worksite video, with output diversity increasing at higher primary ratios. In terms of latency, LLaVA-1.5 maintained a median TTFT of 0.0870--0.0998 seconds across all configurations, while LLaVA-FastViTHD remained at 0.1386--0.1536 seconds. LLaVA-NeXT exhibited the widest TTFT range, from 0.1009 to 0.4667 seconds, with non-monotonic behavior across primary ratios on both videos. The complete UAVLM qualitative scoring is reported in Table \ref{tab:results-qualitative-random}.

\begin{table}[!htbp]
	\centering
	\caption{Baseline qualitative evaluation results, based on vanilla model architectures.}
	\label{tab:results-qualitative-baseline}
	\resizebox{\linewidth}{!}{
	\begin{tabular}{c|c|c|c|c}
	\toprule
	\textbf{Row} & \textbf{Model} & \textbf{Video} & \textbf{TTFT (s)} & \textbf{Accuracy} \\
	\hline
	1 & \multirow{2}{*}{\textbf{LLaVA-1.5}} & beach & 0.0932 & Moderate \\
	2 &  & worksite & 0.0939 & High \\
	\hline
	3 & \multirow{2}{*}{\textbf{LLaVA-NeXT}} & beach & 0.2204 & Low \\
	4 &  & worksite & 0.2311 & Moderate \\
	\hline
	5 & \multirow{2}{*}{\textbf{LLaVA-FastViTHD}} & beach & 0.1464 & Moderate \\
	6 &  & worksite & 0.1517 & High \\
	\bottomrule
	\end{tabular}}
\end{table}

\begin{table}[!htbp]
	\centering
	\caption{Qualitative evaluation results with the UAVLM architecture applied, based on the randomness-based secondary strategy.}
	\label{tab:results-qualitative-random}
	\resizebox{\linewidth}{!}{
	\begin{tabular}{c|c|c|c|c|c}
	\toprule
	\textbf{Row} & \textbf{Model} & \textbf{Video} & \textbf{Reduction Ratio} & \textbf{TTFT (s)} & \textbf{Accuracy} \\
	\hline
	1 & \multirow{6}{*}{\textbf{LLaVA-1.5}} & \multirow{3}{*}{beach} & 50\% & 0.0922 & Moderate \\
	2 &  &  & 75\% & 0.0918 & Moderate \\
	3 &  &  & 90\% & 0.0870 & Moderate \\
	\cline{3-6}
	4 &  & \multirow{3}{*}{worksite} & 50\% & 0.0944 & High \\
	5 &  &  & 75\% & 0.0998 & High \\
	6 &  &  & 90\% & 0.0900 & Moderate \\
	\hline
	7 & \multirow{6}{*}{\textbf{LLaVA-NeXT}} & \multirow{3}{*}{beach} & 50\% & 0.1769 & Low \\
	8 &  &  & 75\% & 0.2589 & Low \\
	9 &  &  & 90\% & 0.1009 & Low \\
	\cline{3-6}
	10 &  & \multirow{3}{*}{worksite} & 50\% & 0.4667 & Low \\
	11 &  &  & 75\% & 0.2568 & Moderate \\
	12 &  &  & 90\% & 0.2661 & Moderate \\
	\hline
	13 & \multirow{6}{*}{\textbf{LLaVA-FastViTHD}} & \multirow{3}{*}{beach} & 50\% & 0.1536 & Moderate \\
	14 &  &  & 75\% & 0.1487 & Moderate \\
	15 &  &  & 90\% & 0.1418 & Moderate \\
	\cline{3-6}
	16 &  & \multirow{3}{*}{worksite} & 50\% & 0.1447 & High \\
	17 &  &  & 75\% & 0.1480 & Moderate \\
	18 &  &  & 90\% & 0.1386 & Moderate \\
	\bottomrule
	\end{tabular}}
\end{table}

\section{\uppercase{Discussion and Conclusions}}
\label{sec:discussion}
This article presents UAVLM as a training-free, two-stage token-pruning module placed between the vision encoder and the projection layer, improving VLM efficiency for UAV deployment without significant performance loss.

Pruning substantially reduced inference latency across all three models while preserving the majority of reasoning performance. At the most aggressive primary pruning ratio of 90\%, LLaVA-1.5 maintained 92.9\% of its baseline accuracy with a 50.2\% reduction in latency, whereas LLaVA-NeXT preserved 93.7\% accuracy and achieved the largest latency reduction of 67.2\%. LLaVA-FastViTHD, which operates from the smallest baseline of 256 tokens, demonstrated the greatest sensitivity, retaining only 75.2\% accuracy at the same pruning ratio. The effectiveness of pruning scales with the baseline visual-token count, as models emitting more tokens can tolerate more aggressive reduction due to the greater redundancy in their longer visual sequences. The randomness-based secondary stage had a limited impact on accuracy, suggesting that the attention-based primary selection already identifies the most relevant tokens. The redundancy-based secondary strategy improved accuracy at a secondary ratio of 25\%, most notably for LLaVA-FastViTHD, but introduced additional computational overhead that counteracted the latency gains from pruning. We implemented this strategy first, and its iterative nature prompted the introduction of the simpler randomness-based alternative. The disparity between the models suggests that the clustering artifact may be more pronounced for vision encoders that produce fewer tokens, where the \texttt{[CLS]} attention is distributed over a smaller spatial grid and thus more susceptible to local concentration.

Qualitative evaluation on real UAV imagery provides an initial assessment of real-time viability. LLaVA-1.5 sustained a median TTFT below 0.10 seconds while preserving Moderate-to-High scene descriptions up to a 75\% primary ratio (Table~\ref{tab:results-qualitative-random}, Rows 1--6), and LLaVA-FastViTHD remained below 0.16 seconds (Rows 13--18). The inverse of these latencies, roughly 11 frames per second for LLaVA-1.5, is only an upper bound on throughput, as it excludes the decoding of each description. End-to-end, the models processed 1.0 to 2.1 frames per second. Pruning thus primarily shortens the time until a response begins, which suits periodic scene understanding, while sustained high-rate operation additionally requires faster decoding, for example through quantization or shorter outputs.

Consistent latency reductions demonstrate the benefit of removing visual tokens before they enter the language model. Sensitivity varied: ScienceQA retained over 90\% accuracy across all settings, while TextVQA was more affected, showing the importance of fine-grained patches for text recognition. Hallucinations present at baseline persisted under pruning, implying their origin lies in the vision encoder or language model, not token selection \cite{tonmoy2024hallucination}. This training-free, pre-projection design addresses key limitations of prior pruning methods that require additional training or operate within the language-model layers \cite{wang2022efficientvlm,chen2024fastv,zhang2025sparsevlm}, and supports the use of penultimate-layer \texttt{[CLS]} attention as an effective proxy for token importance \cite{raghu2022vit}.

While the quantitative analysis primarily benchmarks single-frame tasks, the proposed framework remains compatible with video streaming data, since video streams can be represented as sequences of individual image frames. As the quantitative evaluation used a single fixed seed for each configuration, the stochastic secondary sampling reflects only one instance. All evaluated models employed language backbones with approximately 7 billion parameters, indicating that the relationship between pruning and model capacity warrants further investigation. Additional research directions include deploying UAVLM on embedded edge hardware to assess real-time viability \cite{sharshar2025vlmedge}, extending evaluation to video benchmarks, integrating pruning with complementary techniques such as quantization, and benchmarking against aerial VQA resources such as HRVQA and SAM-VQA \cite{li2024hrvqa,sarkar2023samvqa}. Multi-seed evaluation and studies across language-model scales would further elucidate the efficiency-accuracy trade-off.

Finally, in addition to the pruning module, this article introduces a qualitative evaluation framework for VLMs in UAV scenarios. The framework includes a three-point accuracy rubric, continuous latency measurement, an interactive demonstration program, and representative aerial imagery. The paper also provides a throughput analysis to contextualize the efficiency gains achieved during continuous deployment.

\section*{\uppercase{Acknowledgements}}
The authors thank the Center for Information Technology of the University of Groningen for their support and for providing access to the H\'abr\'ok high-performance computing cluster.
\begin{itemize}
  \item \textbf{Conflicts of Interest:} M.A.S. and A.v.d.W. are employed by AirHub B.V., a commercial UAV service provider. The work was carried out while M.A.S. was a student at the University of Groningen. AirHub B.V. has no commercial interest in the work reported here, and its involvement was limited to supervision on academic supervision. The authors have no other conflicts of interest or competing interests to declare in the context of this paper.
  \item \textbf{Financial and other Support:} AirHub B.V. provided in-kind support in the form of academic supervision. No funding was received for the work reported here.
  \item \textbf{Author Contributions:} M.A.S. conceived the method, implemented the software, conducted the experiments, and wrote the manuscript. A.v.d.W. and M.A.D. supervised the work and reviewed and edited the manuscript.
  \item \textbf{Data Sharing:} The code and data used in this study are available from the corresponding author upon reasonable request.
  \item \textbf{AI Tools:} Claude Opus 5.5 (Anthropic) was used to adapt the manuscript to the conference template, where all content was reviewed and verified by the authors.
\end{itemize}


\begin{thebibliography}{}

\bibitem[Achiam et~al., 2024]{openai2024gpt4}
Achiam, J., Adler, S., Agarwal, S., Ahmad, L., Akkaya, I., Aleman, F.~L., Almeida, D., Altenschmidt, J., Altman, S., Anadkat, S., et~al. (2024).
\newblock {GPT-4} technical report.
\newblock arXiv:2303.08774.

\bibitem[Ahmed et~al., 2022]{ahmed2022uavadvances}
Ahmed, F., Mohanta, J., Keshari, A., and Yadav, P.~S. (2022).
\newblock Recent advances in unmanned aerial vehicles: a review.
\newblock {\em Arabian Journal for Science and Engineering}, 47(7):7963--7984.

\bibitem[Antol et~al., 2015]{antol2015vqa}
Antol, S., Agrawal, A., Lu, J., Mitchell, M., Batra, D., Zitnick, C.~L., and Parikh, D. (2015).
\newblock {VQA}: {V}isual {Q}uestion {A}nswering.
\newblock In {\em International Conference on Computer Vision (ICCV)}.

\bibitem[Bai et~al., 2023]{bai2023qwen}
Bai, J., Bai, S., Chu, Y., Cui, Z., Dang, K., Deng, X., Fan, Y., Ge, W., Han, Y., Huang, F., Hui, B., Ji, L., Li, M., Lin, J., Lin, R., Liu, D., Liu, G., Lu, C., Lu, K., Ma, J., Men, R., Ren, X., Ren, X., Tan, C., Tan, S., Tu, J., Wang, P., Wang, S., Wang, W., Wu, S., Xu, B., Xu, J., Yang, A., Yang, H., Yang, J., Yang, S., Yao, Y., Yu, B., Yuan, H., Yuan, Z., Zhang, J., Zhang, X., Zhang, Y., Zhang, Z., Zhou, C., Zhou, J., Zhou, X., and Zhu, T. (2023).
\newblock Qwen technical report.
\newblock arXiv:2309.16609.

\bibitem[Chang et~al., 2024]{chang2024llmeval}
Chang, Y., Wang, X., Wang, J., Wu, Y., Yang, L., Zhu, K., Chen, H., Yi, X., Wang, C., Wang, Y., Ye, W., Zhang, Y., Chang, Y., Yu, P.~S., Yang, Q., and Xie, X. (2024).
\newblock A survey on evaluation of large language models.
\newblock {\em ACM Trans. Intell. Syst. Technol.}, 15(3).

\bibitem[Chen et~al., 2024]{chen2024fastv}
Chen, L., Zhao, H., Liu, T., Bai, S., Lin, J., Zhou, C., and Chang, B. (2024).
\newblock An image is worth 1/2 tokens after layer 2: Plug-and-play inference acceleration for large vision-language models.
\newblock arXiv:2403.06764.

\bibitem[Chiang et~al., 2023]{chiang2023vicuna}
Chiang, W.-L., Li, Z., Lin, Z., Sheng, Y., Wu, Z., Zhang, H., Zheng, L., Zhuang, S., Zhuang, Y., Gonzalez, J.~E., Stoica, I., and Xing, E.~P. (2023).
\newblock Vicuna: An open-source chatbot impressing {GPT-4} with 90\%* {ChatGPT} quality.
\newblock LMSYS Org blog post.

\bibitem[Cocchi et~al., 2025]{cocchi2025llavamore}
Cocchi, F., Moratelli, N., Caffagni, D., Sarto, S., Baraldi, L., Cornia, M., and Cucchiara, R. (2025).
\newblock {LLaVA-MORE}: A comparative study of {LLMs} and visual backbones for enhanced visual instruction tuning.
\newblock In {\em Proceedings of the IEEE/CVF International Conference on Computer Vision (ICCV) Workshops}, pages 4278--4288.

\bibitem[Dai et~al., 2023]{dai2023instructblip}
Dai, W., Li, J., LI, D., Tiong, A., Zhao, J., Wang, W., Li, B., Fung, P.~N., and Hoi, S. (2023).
\newblock {InstructBLIP}: Towards general-purpose vision-language models with instruction tuning.
\newblock In Oh, A., Naumann, T., Globerson, A., Saenko, K., Hardt, M., and Levine, S., editors, {\em Advances in Neural Information Processing Systems}, volume~36, pages 49250--49267. Curran Associates, Inc.

\bibitem[Deng et~al., 2009]{deng2009imagenet}
Deng, J., Dong, W., Socher, R., Li, L.-J., Li, K., and Fei-Fei, L. (2009).
\newblock {ImageNet}: A large-scale hierarchical image database.
\newblock In {\em 2009 IEEE Conference on Computer Vision and Pattern Recognition}, pages 248--255.

\bibitem[Devlin et~al., 2019]{devlin2019bert}
Devlin, J., Chang, M.-W., Lee, K., and Toutanova, K. (2019).
\newblock {BERT}: Pre-training of deep bidirectional transformers for language understanding.
\newblock In {\em Proceedings of the 2019 Conference of the North {A}merican Chapter of the Association for Computational Linguistics: Human Language Technologies, Volume 1 (Long and Short Papers)}, pages 4171--4186. Association for Computational Linguistics.

\bibitem[Dosovitskiy et~al., 2021]{dosovitskiy2021vit}
Dosovitskiy, A., Beyer, L., Kolesnikov, A., Weissenborn, D., Zhai, X., Unterthiner, T., Dehghani, M., Minderer, M., Heigold, G., Gelly, S., Uszkoreit, J., and Houlsby, N. (2021).
\newblock An image is worth 16x16 words: Transformers for image recognition at scale.
\newblock arXiv:2010.11929.

\bibitem[Elmeseiry et~al., 2021]{elmeseiry2021uav}
Elmeseiry, N., Alshaer, N., and Ismail, T. (2021).
\newblock A detailed survey and future directions of unmanned aerial vehicles ({UAVs}) with potential applications.
\newblock {\em Aerospace}, 8(12).

\bibitem[Fu et~al., 2024]{fu2024mme}
Fu, C., Chen, P., Shen, Y., Qin, Y., Zhang, M., Lin, X., Yang, J., Zheng, X., Li, K., Sun, X., Wu, Y., and Ji, R. (2024).
\newblock {MME}: A comprehensive evaluation benchmark for multimodal large language models.
\newblock arXiv:2306.13394.

\bibitem[He et~al., 2021]{he2021deberta}
He, P., Liu, X., Gao, J., and Chen, W. (2021).
\newblock {DeBERTa}: Decoding-enhanced {BERT} with disentangled attention.
\newblock arXiv:2006.03654.

\bibitem[Huang et~al., 2024]{huang2024lmm}
Huang, D., Yan, C., Li, Q., and Peng, X. (2024).
\newblock From large language models to large multimodal models: A literature review.
\newblock {\em Applied Sciences}, 14(12).

\bibitem[Hudson and Manning, 2019]{hudson2019gqa}
Hudson, D.~A. and Manning, C.~D. (2019).
\newblock {GQA}: A new dataset for real-world visual reasoning and compositional question answering.
\newblock In {\em Proceedings of the IEEE/CVF Conference on Computer Vision and Pattern Recognition (CVPR)}, pages 6700--6709.

\bibitem[Jiang et~al., 2023]{jiang2023mistral}
Jiang, A.~Q., Sablayrolles, A., Mensch, A., Bamford, C., Chaplot, D.~S., de~las Casas, D., Bressand, F., Lengyel, G., Lample, G., Saulnier, L., Lavaud, L.~R., Lachaux, M.-A., Stock, P., Scao, T.~L., Lavril, T., Wang, T., Lacroix, T., and Sayed, W.~E. (2023).
\newblock Mistral 7b.
\newblock arXiv:2310.06825.

\bibitem[Krichen and Abdalzaher, 2023]{krichen2023uavdisaster}
Krichen, M. and Abdalzaher, M.~S. (2023).
\newblock Advances in {AI} and drone-based natural disaster management: A survey.
\newblock In {\em 2023 20th ACS/IEEE International Conference on Computer Systems and Applications (AICCSA)}, pages 1--6.

\bibitem[Lan et~al., 2020]{lan2020albert}
Lan, Z., Chen, M., Goodman, S., Gimpel, K., Sharma, P., and Soricut, R. (2020).
\newblock {ALBERT}: A lite {BERT} for self-supervised learning of language representations.
\newblock arXiv:1909.11942.

\bibitem[Lewis et~al., 2019]{lewis2019bart}
Lewis, M., Liu, Y., Goyal, N., Ghazvininejad, M., Mohamed, A., Levy, O., Stoyanov, V., and Zettlemoyer, L. (2019).
\newblock {BART}: Denoising sequence-to-sequence pre-training for natural language generation, translation, and comprehension.
\newblock arXiv:1910.13461.

\bibitem[Li et~al., 2023a]{li2023blip2}
Li, J., Li, D., Savarese, S., and Hoi, S. (2023a).
\newblock {BLIP}-2: Bootstrapping language-image pre-training with frozen image encoders and large language models.
\newblock In Krause, A., Brunskill, E., Cho, K., Engelhardt, B., Sabato, S., and Scarlett, J., editors, {\em Proceedings of the 40th International Conference on Machine Learning}, volume 202 of {\em Proceedings of Machine Learning Research}, pages 19730--19742. PMLR.

\bibitem[Li et~al., 2024]{li2024hrvqa}
Li, K., Vosselman, G., and Yang, M.~Y. (2024).
\newblock {HRVQA}: A visual question answering benchmark for high-resolution aerial images.
\newblock {\em ISPRS Journal of Photogrammetry and Remote Sensing}, 214:65--81.

\bibitem[Li et~al., 2023b]{li2023pope}
Li, Y., Du, Y., Zhou, K., Wang, J., Zhao, W.~X., and Wen, J.-R. (2023b).
\newblock Evaluating object hallucination in large vision-language models.
\newblock arXiv:2305.10355.

\bibitem[Liu et~al., 2024a]{liu2024improvedllava}
Liu, H., Li, C., Li, Y., and Lee, Y.~J. (2024a).
\newblock Improved baselines with visual instruction tuning.
\newblock arXiv:2310.03744.

\bibitem[Liu et~al., 2024b]{liu2024llavanext}
Liu, H., Li, C., Li, Y., Li, B., Zhang, Y., Shen, S., and Lee, Y.~J. (2024b).
\newblock {LLaVA-NeXT}: Improved reasoning, {OCR}, and world knowledge.
\newblock LLaVA project blog post.

\bibitem[Liu et~al., 2023]{liu2023llava}
Liu, H., Li, C., Wu, Q., and Lee, Y.~J. (2023).
\newblock Visual instruction tuning.
\newblock In {\em Advances in Neural Information Processing Systems}, volume~36, pages 34892--34916. Curran Associates, Inc.

\bibitem[Liu et~al., 2019]{liu2019roberta}
Liu, Y., Ott, M., Goyal, N., Du, J., Joshi, M., Chen, D., Levy, O., Lewis, M., Zettlemoyer, L., and Stoyanov, V. (2019).
\newblock {RoBERTa}: A robustly optimized {BERT} pretraining approach.
\newblock arXiv:1907.11692.

\bibitem[Lu et~al., 2022]{lu2022scienceqa}
Lu, P., Mishra, S., Xia, T., Qiu, L., Chang, K.-W., Zhu, S.-C., Tafjord, O., Clark, P., and Kalyan, A. (2022).
\newblock Learn to explain: Multimodal reasoning via thought chains for science question answering.
\newblock In {\em Advances in Neural Information Processing Systems}, volume~35, pages 2507--2521. Curran Associates, Inc.

\bibitem[Mohamed et~al., 2020]{mohamed2020uavsmartcities}
Mohamed, N., Al-Jaroodi, J., Jawhar, I., Idries, A., and Mohammed, F. (2020).
\newblock Unmanned aerial vehicles applications in future smart cities.
\newblock {\em Technological forecasting and social change}, 153:119293.

\bibitem[Radford et~al., 2021]{radford2021clip}
Radford, A., Kim, J.~W., Hallacy, C., Ramesh, A., Goh, G., Agarwal, S., Sastry, G., Askell, A., Mishkin, P., Clark, J., Krueger, G., and Sutskever, I. (2021).
\newblock Learning transferable visual models from natural language supervision.
\newblock In {\em Proceedings of the 38th International Conference on Machine Learning}, pages 8748--8763.

\bibitem[Radford et~al., 2018]{radford2018gpt}
Radford, A., Narasimhan, K., Salimans, T., and Sutskever, I. (2018).
\newblock Improving language understanding by generative pre-training.
\newblock OpenAI technical report.

\bibitem[Radford et~al., 2019]{radford2019zeroshot}
Radford, A., Wu, J., Child, R., Luan, D., Amodei, D., Sutskever, I., et~al. (2019).
\newblock Language models are unsupervised multitask learners.
\newblock {\em OpenAI blog}, 1(8):9.

\bibitem[Raffel et~al., 2020]{raffel2020t5}
Raffel, C., Shazeer, N., Roberts, A., Lee, K., Narang, S., Matena, M., Zhou, Y., Li, W., and Liu, P.~J. (2020).
\newblock Exploring the limits of transfer learning with a unified text-to-text transformer.
\newblock {\em Journal of Machine Learning Research}, 21(140):1--67.

\bibitem[Raghu et~al., 2022]{raghu2022vit}
Raghu, M., Unterthiner, T., Kornblith, S., Zhang, C., and Dosovitskiy, A. (2022).
\newblock Do vision transformers see like convolutional neural networks?
\newblock arXiv:2108.08810.

\bibitem[Sarkar et~al., 2023]{sarkar2023samvqa}
Sarkar, A., Chowdhury, T., Murphy, R.~R., Gangopadhyay, A., and Rahnemoonfar, M. (2023).
\newblock {SAM-VQA}: Supervised attention-based visual question answering model for post-disaster damage assessment on remote sensing imagery.
\newblock {\em IEEE Transactions on Geoscience and Remote Sensing}, 61:1--16.

\bibitem[Sharshar et~al., 2025]{sharshar2025vlmedge}
Sharshar, A., Khan, L.~U., Ullah, W., and Guizani, M. (2025).
\newblock Vision-language models for edge networks: A comprehensive survey.
\newblock {\em IEEE Internet of Things Journal}, 12(16):32701--32724.

\bibitem[Singh et~al., 2019]{singh2019textvqa}
Singh, A., Natarajan, V., Shah, M., Jiang, Y., Chen, X., Batra, D., Parikh, D., and Rohrbach, M. (2019).
\newblock Towards {VQA} models that can read.
\newblock In {\em Proceedings of the IEEE/CVF Conference on Computer Vision and Pattern Recognition (CVPR)}, pages 8317--8326.

\bibitem[Tay et~al., 2023]{tay2023ul2}
Tay, Y., Dehghani, M., Tran, V.~Q., Garcia, X., Wei, J., Wang, X., Chung, H.~W., Shakeri, S., Bahri, D., Schuster, T., Zheng, H.~S., Zhou, D., Houlsby, N., and Metzler, D. (2023).
\newblock {UL2}: Unifying language learning paradigms.
\newblock arXiv:2205.05131.

\bibitem[Team et~al., 2025]{geminiteam2025gemini}
Team, G., Anil, R., Borgeaud, S., Alayrac, J.-B., Yu, J., Soricut, R., Schalkwyk, J., Dai, A.~M., Hauth, A., Millican, K., et~al. (2025).
\newblock Gemini: A family of highly capable multimodal models.
\newblock arXiv:2312.11805.

\bibitem[Tonmoy et~al., 2024]{tonmoy2024hallucination}
Tonmoy, S. M. T.~I., Zaman, S. M.~M., Jain, V., Rani, A., Rawte, V., Chadha, A., and Das, A. (2024).
\newblock A comprehensive survey of hallucination mitigation techniques in large language models.
\newblock arXiv:2401.01313.

\bibitem[Touvron et~al., 2023]{touvron2023llama}
Touvron, H., Lavril, T., Izacard, G., Martinet, X., Lachaux, M.-A., Lacroix, T., Rozière, B., Goyal, N., Hambro, E., Azhar, F., Rodriguez, A., Joulin, A., Grave, E., and Lample, G. (2023).
\newblock {LLaMA}: Open and efficient foundation language models.
\newblock arXiv:2302.13971.

\bibitem[Vasu et~al., 2025]{vasu2025fastvlm}
Vasu, P. K.~A., Faghri, F., Li, C.-L., Koc, C., True, N., Antony, A., Santhanam, G., Gabriel, J., Grasch, P., Tuzel, O., and Pouransari, H. (2025).
\newblock {FastVLM}: Efficient vision encoding for vision language models.
\newblock arXiv:2412.13303.

\bibitem[Vasu et~al., 2023]{vasu2023fastvit}
Vasu, P. K.~A., Gabriel, J., Zhu, J., Tuzel, O., and Ranjan, A. (2023).
\newblock {FastViT}: A fast hybrid vision transformer using structural reparameterization.
\newblock In {\em Proceedings of the IEEE/CVF International Conference on Computer Vision (ICCV)}, pages 5785--5795.

\bibitem[Vasu et~al., 2024]{vasu2024mobileclip}
Vasu, P. K.~A., Pouransari, H., Faghri, F., Vemulapalli, R., and Tuzel, O. (2024).
\newblock {MobileCLIP}: Fast image-text models through multi-modal reinforced training.
\newblock In {\em Proceedings of the IEEE/CVF Conference on Computer Vision and Pattern Recognition (CVPR)}, pages 15963--15974.

\bibitem[Vaswani et~al., 2017]{vaswani2017attention}
Vaswani, A., Shazeer, N., Parmar, N., Uszkoreit, J., Jones, L., Gomez, A.~N., Kaiser, L.~u., and Polosukhin, I. (2017).
\newblock Attention is all you need.
\newblock In {\em Advances in Neural Information Processing Systems}, volume~30. Curran Associates, Inc.

\bibitem[Voulodimos et~al., 2018]{voulodimos2018computervision}
Voulodimos, A., Doulamis, N., Doulamis, A., and Protopapadakis, E. (2018).
\newblock Deep learning for computer vision: A brief review.
\newblock {\em Computational intelligence and neuroscience}, 2018(1):7068349.

\bibitem[Wang et~al., 2022]{wang2022efficientvlm}
Wang, T., Zhou, W., Zeng, Y., and Zhang, X. (2022).
\newblock {EfficientVLM}: Fast and accurate vision-language models via knowledge distillation and modal-adaptive pruning.
\newblock arXiv:2210.07795.

\bibitem[Yang et~al., 2024]{yang2024qwen2}
Yang, A., Yang, B., Hui, B., Zheng, B., Yu, B., Zhou, C., Li, C., Li, C., Liu, D., Huang, F., Dong, G., Wei, H., Lin, H., Tang, J., Wang, J., Yang, J., Tu, J., Zhang, J., Ma, J., Yang, J., Xu, J., Zhou, J., Bai, J., He, J., Lin, J., Dang, K., Lu, K., Chen, K., Yang, K., Li, M., Xue, M., Ni, N., Zhang, P., Wang, P., Peng, R., Men, R., Gao, R., Lin, R., Wang, S., Bai, S., Tan, S., Zhu, T., Li, T., Liu, T., Ge, W., Deng, X., Zhou, X., Ren, X., Zhang, X., Wei, X., Ren, X., Liu, X., Fan, Y., Yao, Y., Zhang, Y., Wan, Y., Chu, Y., Liu, Y., Cui, Z., Zhang, Z., Guo, Z., and Fan, Z. (2024).
\newblock Qwen2 technical report.
\newblock arXiv:2407.10671.

\bibitem[Zhang et~al., 2024a]{zhang2024vlm}
Zhang, J., Huang, J., Jin, S., and Lu, S. (2024a).
\newblock Vision-language models for vision tasks: A survey.
\newblock {\em IEEE Transactions on Pattern Analysis and Machine Intelligence}, 46(8):5625--5644.

\bibitem[Zhang et~al., 2024b]{zhang2024lmmseval}
Zhang, K., Li, B., Zhang, P., Pu, F., Cahyono, J.~A., Hu, K., Liu, S., Zhang, Y., Yang, J., Li, C., and Liu, Z. (2024b).
\newblock {LMMs-Eval}: Reality check on the evaluation of large multimodal models.
\newblock arXiv:2407.12772.

\bibitem[Zhang et~al., 2025a]{zhang2025fastervlm}
Zhang, Q., Cheng, A., Lu, M., Zhang, R., Zhuo, Z., Cao, J., Guo, S., She, Q., and Zhang, S. (2025a).
\newblock Beyond text-visual attention: Exploiting visual cues for effective token pruning in {VLMs}.
\newblock arXiv:2412.01818.

\bibitem[Zhang et~al., 2025b]{zhang2025sparsevlm}
Zhang, Y., Fan, C.-K., Ma, J., Zheng, W., Huang, T., Cheng, K., Gudovskiy, D., Okuno, T., Nakata, Y., Keutzer, K., and Zhang, S. (2025b).
\newblock {SparseVLM}: Visual token sparsification for efficient vision-language model inference.
\newblock arXiv:2410.04417.

\bibitem[Zhang et~al., 2025c]{zhang2025mmerealworld}
Zhang, Y.-F., Zhang, H., Tian, H., Fu, C., Zhang, S., Wu, J., Li, F., Wang, K., Wen, Q., Zhang, Z., Wang, L., Jin, R., and Tan, T. (2025c).
\newblock {MME-RealWorld}: Could your multimodal {LLM} challenge high-resolution real-world scenarios that are difficult for humans?
\newblock arXiv:2408.13257.

\bibitem[Zhao et~al., 2025]{zhao2025llm}
Zhao, W.~X., Zhou, K., Li, J., Tang, T., Wang, X., Hou, Y., Min, Y., Zhang, B., Zhang, J., Dong, Z., Du, Y., Yang, C., Chen, Y., Chen, Z., Jiang, J., Ren, R., Li, Y., Tang, X., Liu, Z., Liu, P., Nie, J.-Y., and Wen, J.-R. (2025).
\newblock A survey of large language models.
\newblock arXiv:2303.18223.

\bibitem[Zhu et~al., 2023]{zhu2023minigpt4}
Zhu, D., Chen, J., Shen, X., Li, X., and Elhoseiny, M. (2023).
\newblock {MiniGPT-4}: Enhancing vision-language understanding with advanced large language models.
\newblock arXiv:2304.10592.

\end{thebibliography}

\end{document}